%% file: main.tex
\documentclass{article}

\usepackage{microtype}
\usepackage{graphicx}
\usepackage{subcaption}
\usepackage{booktabs}
\usepackage{hyperref}

\usepackage[preprint]{icml2027}

\usepackage{amsmath}
\usepackage{amssymb}
\usepackage{mathtools}
\usepackage{float}
\usepackage{placeins}
\usepackage{xurl}

\newcommand{\paperfigure}[2]{%
    \includegraphics[width=#1]{#2}%
}

\icmltitlerunning{Beyond Visual Recognition:
Image-Defined Traversal in Vision-Language Models}

\begin{document}

\twocolumn[
\icmltitle{Beyond Visual Recognition:
Task-Dependent Access and Image-Defined Traversal
in Vision-Language Models}

\begin{icmlauthorlist}
    \icmlauthor{Clara Petrova}{mit,iaifi}
    \icmlauthor{Zhuo Chen}{mit,iaifi}
    \icmlauthor{Marin Solja\v{c}i\'c}{mit,iaifi}
\end{icmlauthorlist}

\icmlaffiliation{mit}{Department of Physics,
Massachusetts Institute of Technology,
Cambridge, MA, USA}

\icmlaffiliation{iaifi}{NSF AI Institute for
Artificial Intelligence and Fundamental Interactions,
Cambridge, MA, USA}

\icmlcorrespondingauthor{Clara Petrova}{clara\_m@mit.edu}

\icmlkeywords{Vision-Language Models, Visual Reasoning,
Mechanistic Interpretability}

\vskip 0.3in
]

\printAffiliationsAndNotice{}
\begin{abstract}
We investigate image-defined traversal through tasks that vary in how readily their visual instructions can be verbalized and how far their processing orders depart from conventional spatial traversal. Our behavioral tasks range from glyph-conditioned branching to visual-key retrieval, symbolic traversal, and non-raster processing of natural-image grids. In behavioral evaluations,  Gemini 3.1 Pro exhibits traversal failures despite strong recognition of individual visual elements. Mechanistic experiments with the open-weight Qwen3.6-27B reveal that increasing visual density substantially impairs ordinal judgments despite preserved object localization. Activation patching further reveals that visual information encoded in prompt coordinates exerts greater influence during high-jump than raster traversal. Blocking direct visual access during generation reduces this difference. Our findings suggest that VLM failures arise not only from limitations in visual perception, but also from difficulties adapting how visual information is accessed and used.

\end{abstract}

\section{Introduction}

Recognizing the individual elements of an image does not necessarily imply the ability to use them in a subsequent computation. Following an unconventional path whose continuation depends on a previously encountered visual pattern may require distinguishing that pattern from its neighbors by its ordinal position and repeatedly consulting the image as the traversal unfolds. 

VLMs exhibit a reliance on linguistic
priors and semantic anchors, even in tasks requiring
fine-grained visual perception
~\cite{zhao2024looking,fu2024blink,chen2026babyvision,
shahgir2026words}. Prior work has documented difficulties
in visual path following, graph reasoning, maze navigation,
and dense spatial transcription
~\cite{petrova2026traversalbench,li2024visiongraph,
rodriguez2026maze,zhang2026grid2matrix,park2025generalizing}. Recent mechanistic studies identify content-independent
spatial indices supporting visual feature binding and
retrieval, trace binding failures to interference in these
indices~\cite{assouel2025visual}, and identify spatially
distributed ordinal representations~\cite{cui2026spatial}.
(For extended related work, see Appendix~\ref{app:related_work}.) We investigate whether VLMs can flexibly adapt how they access and use visual information to the computational demands of a task.

We make three contributions. First, we introduce controlled
traversal tasks that separate visual matching, path-indexed
key retrieval, symbolic transition execution, and prescribed
processing order. Second, we characterize traversal failures
through matched recognition controls and spatial error
analyses, isolating sensitivity to processing order while
holding visual content fixed. Third, we investigate how
visual occupancy affects the accessibility of ordinal
information and how traversal order affects reliance on
visual information encoded during prompt processing versus
direct visual access during generation.

\begin{figure*}
    \centering
    \paperfigure{\textwidth}
    {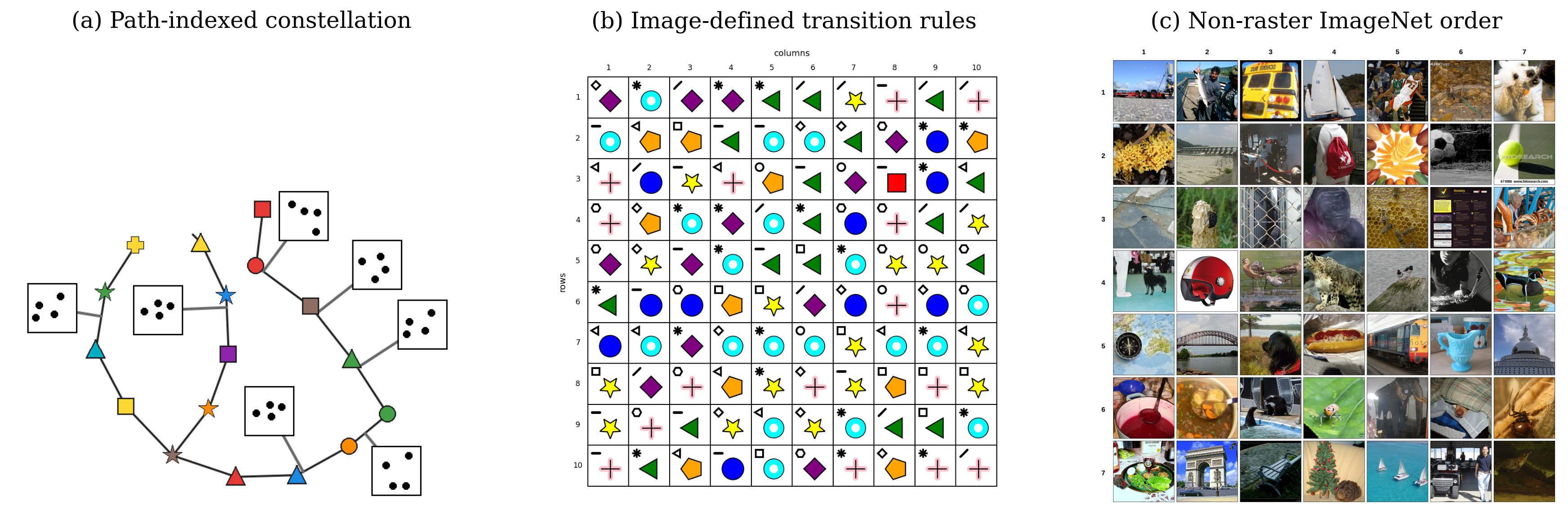}
    \caption{\textbf{Image-defined traversal tasks.}
    Traversal is governed by a visual
pattern encountered along a path (a), symbolic
cell-specific transition rules (b), or an explicitly
prescribed non-raster coordinate sequence (c).}
    \label{fig:benchmark_overview}
\end{figure*}

\section{Benchmark Design}
\label{sec:benchmark}

\begin{figure}[t]
    \centering
    \paperfigure{.9\columnwidth}{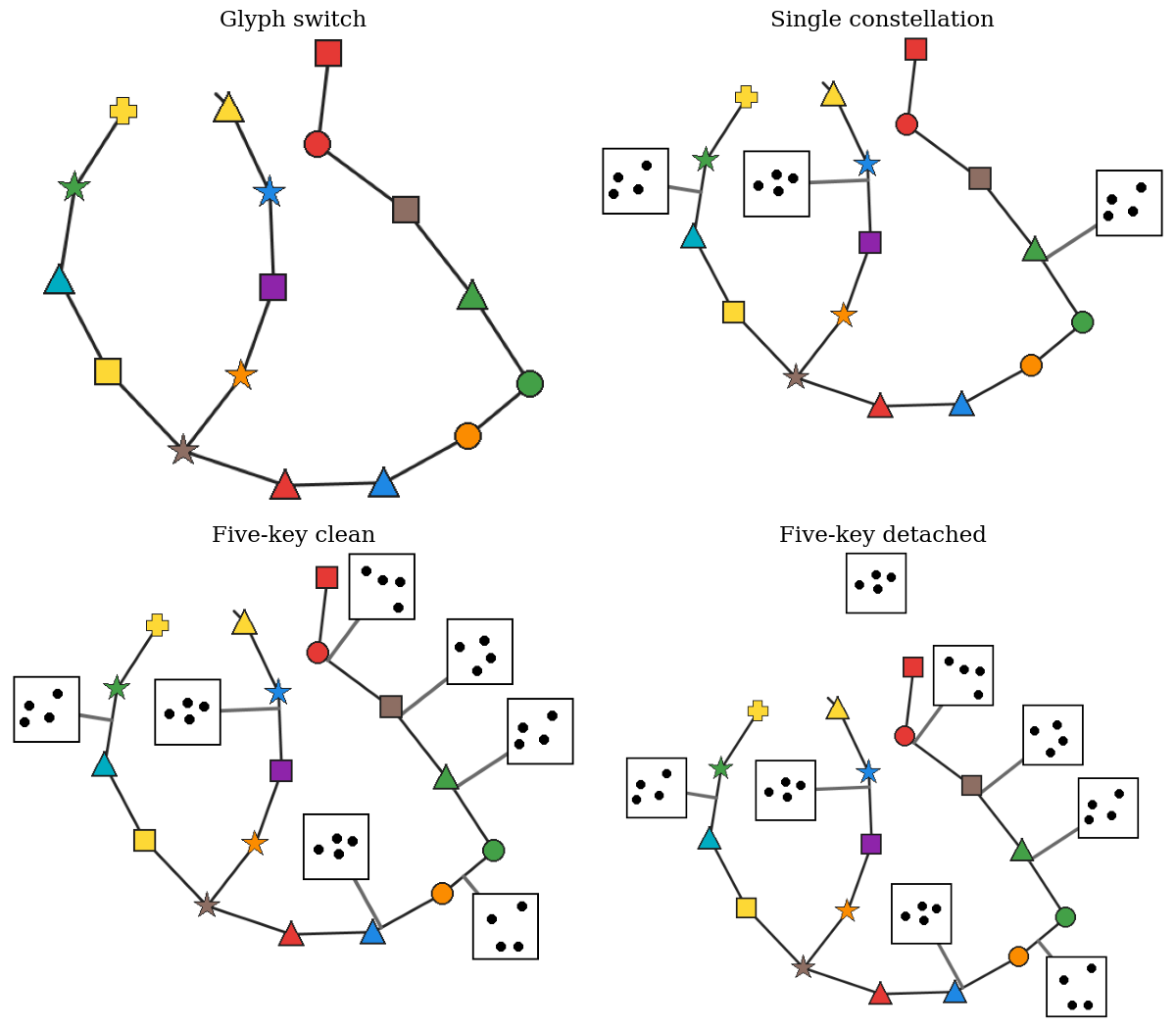}
    \caption{\textbf{Matched visual-key branching conditions.} Evaluated examples from one stimulus family illustrate glyph-conditioned branching, single-constellation matching, five-key retrieval, and five-key retrieval with a detached distractor. The constellation examples use the third target index.}
    \label{fig:task1_examples}
\end{figure}

We construct three families of tasks with exact, ordered outputs (Fig.\ref{fig:benchmark_overview}). The first varies the visual state used to choose a path continuation, the second varies the transition rules governing a traversal, and the third varies the order in which fixed visual content must be reported. We evaluate Gemini 3.1 Pro Preview with low reasoning effort in the benchmark experiments below.

\subsection*{Task 1: Visual-state-conditioned branching}
\label{sec:task1}

Starting from non-self-intersecting TraversalBench paths, we attach a minimally tortuous branch to produce two possible continuations. The model reports the ordered glyph sequence along the path, following only the correct branch after the fork. We vary how the appropriate continuation is determined (Fig.~\ref{fig:task1_examples}).

\noindent\textbf{Glyph-conditioned branching.} A discrete glyph trigger determines the correct branch. The relevant control state is readily verbalizable, while the task still requires delayed branch selection and ordered path reporting.

\noindent\textbf{Single-constellation branching.} A visual constellation on the pre-fork path provides a key; the model chooses the branch whose associated constellation matches it. The arbitrary arrangement is less amenable to concise linguistic description than a glyph identity. 

\noindent\textbf{Path-indexed constellation retrieval.} Five distinct candidate constellations are placed along the pre-fork path. The prompt identifies the $n$th encountered constellation as the branch key. Successful branch selection now requires identifying the relevant key by traversal position in addition to matching its visual pattern.

\noindent\textbf{Detached distractor.} We add a visually salient constellation that is not attached to the traversed path, while preserving the task-defined target and continuation. This tests whether path membership constrains which visual states are used for the decision.

The unified evaluation comprises 30 matched stimulus families and 17 queries per family: two glyph-trigger conditions (e.g. if a trigger glyph is present, choose a given branch) and five target-index queries (in terms of placement on the trunk) for each of the three constellation conditions (510 responses). We report complete-path exact match and branch correctness separately.  We compare the predicted sequence of markers after the fork with the ground-truth marker 
sequences of both candidate branches using Levenshtein 
distance (the minimum number of insertions, deletions, 
and substitutions required to transform one sequence 
into another). The predicted branch is identified as 
the one with the smaller distance. A prediction is 
counted as correct only if the correct branch is 
strictly closer; ties and missing branch predictions 
are counted as failures.

\subsection*{Task 2: Symbolic image-defined traversal}
\label{sec:task2}
\begin{figure}[t]
    \centering
    \paperfigure{0.69\columnwidth}
        {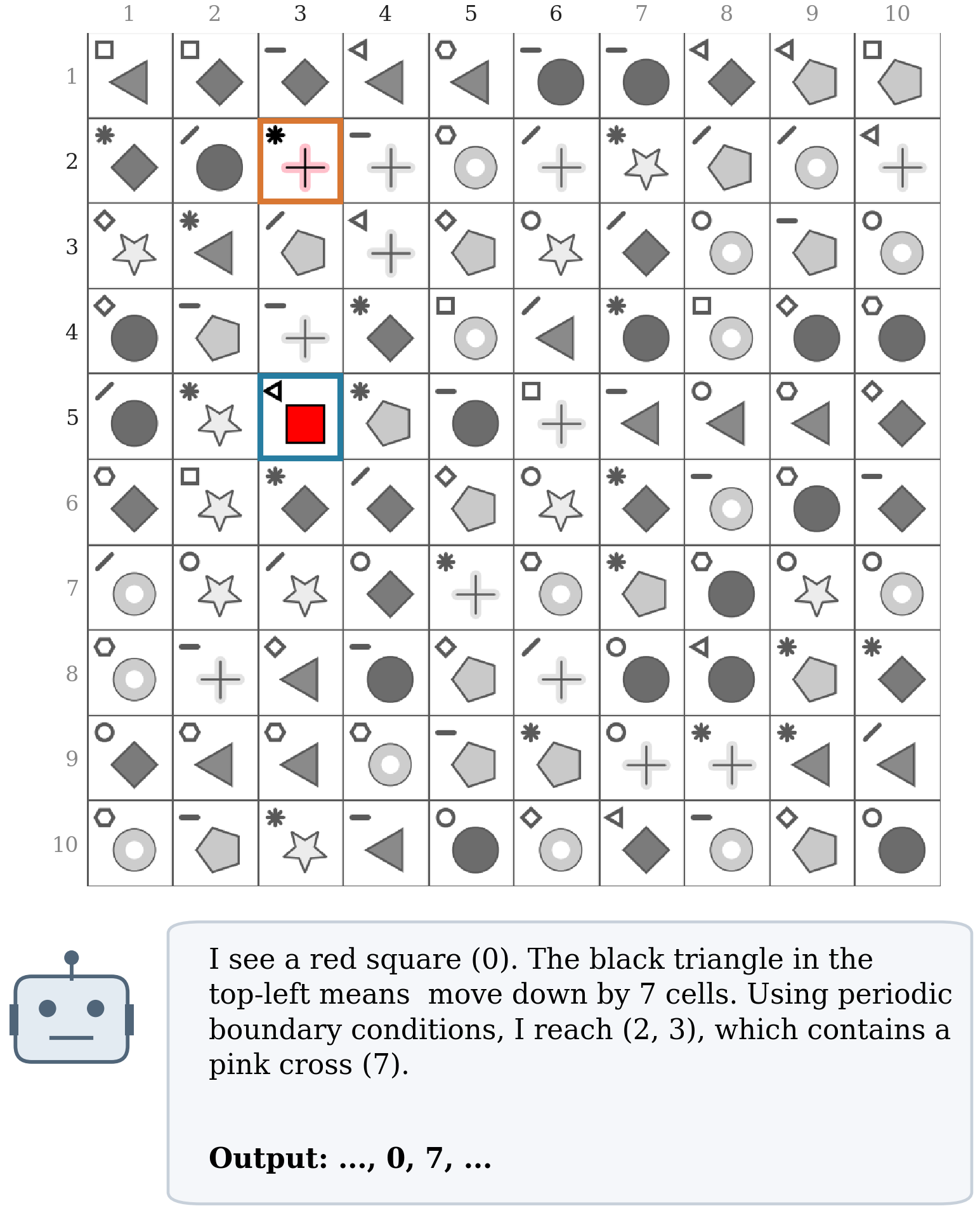}
    \caption{\textbf{Symbolic image-defined traversal.}
    The central colored shape determines the reported category,
    while the corner glyph determines the subsequent spatial
    transition according to the supplied legend.
    We illustrate one transition from an evaluated stimulus,
    with irrelevant cells faded for clarity and an example
    of the intended reasoning below.}
    \label{fig:task2_reasoning}
\end{figure}
Rather than drawing a path explicitly, we specify transitions through a grid of symbols. The upper-left symbol of a grid cell encodes a motion, according to a supplied legend in the text prompt. 

The model must report the shape and color of the  central figure of a given grid cell upon landing on it (Fig~\ref{fig:task2_reasoning}). The model must report the cell categories encountered over 42 successive positions. The possible motions encoded by the upper-left control glyph are jumps in one of eight directions: four cardinal and 
four diagonal. 
We evaluate ordinary periodic boundary conditions with
diagonal/cardinal jump lengths of 4/7 and 8/9 unit steps,
as well as helical and Klein-bottle boundary conditions
with jump lengths of 4/7 (Appendix~\ref{app:task2_prompts},
Fig.~\ref{fig:task2_rules}).
A cardinal step changes one coordinate by one cell, 
whereas a diagonal step changes both coordinates by 
one cell. The main evaluation uses textual legends 
in all four conditions, so that reading a visual legend 
is not an additional source of difficulty. Each family has 200 evaluated trajectories.

\subsection*{Task 3: Prescribed non-raster traversal}
\label{sec:task3}

\begin{figure}
    \centering
    \paperfigure{\columnwidth}{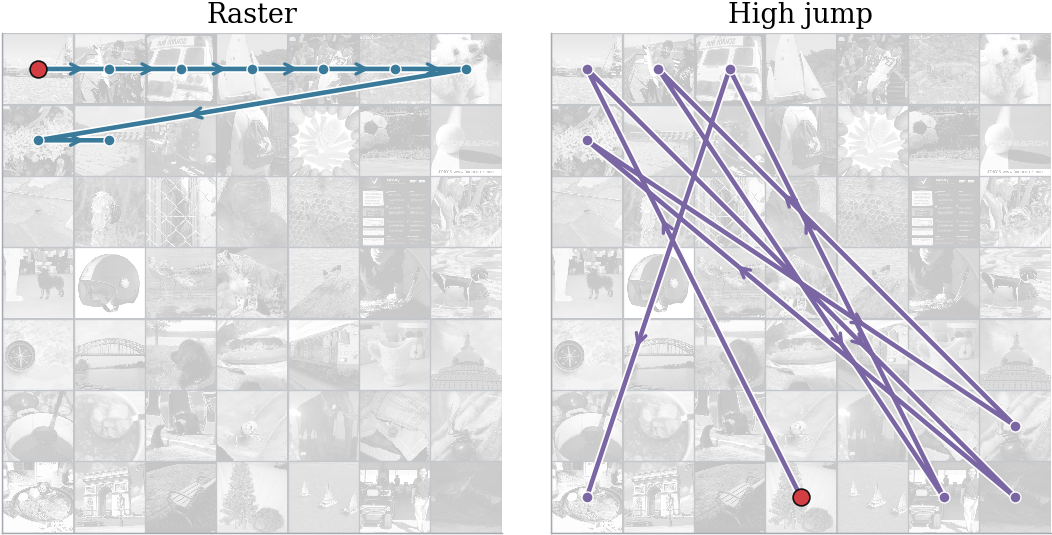}
    \caption{\textbf{Task 3: Raster and high-jump processing orders.} The first nine positions of two evaluated orders on the same $7\times7$ grid. The photographs are grayed-out to make the ordering visible; both complete sequences visit every cell once.}
    \label{fig:task3_orders}
\end{figure}

We arrange ImageNet photographs~\cite{deng2009imagenet} in $N\times N$ grids and supply a table of candidate class labels and the grid dimensions. The model reports the class associated with each requested cell in the specified order. We compare raster traversal (left to right, top to bottom) against a high-jump permutation requiring repeated large spatial displacements (Fig.~\ref{fig:task3_orders}). Unlike Tasks 1 and 2, \textit{the processing order is supplied explicitly} rather than inferred from visually encoded information. The visual content and cell-to-class mapping are fixed across both processing orders. We evaluate 100 matched grids at each of $N=7,8,9$ and score the proportion of correct cell-to-label assignments. For comparison, independent single-coordinate recognition queries retain the entire image grid.

\section{Behavioral Results}
\label{sec:behavior}

\subsection*{Difficulty increases with number of non-verbalizable keys}
\begin{table}
    \centering
    \caption{\textbf{Task 1: Visual-key branching accuracy.}
    Complete-path exact match and branch selection accuracy
    across 30 matched stimulus families. Path-indexed key
    retrieval is substantially harder than isolated matching.}
    \label{tab:task1_decomposition}
    \small
    \setlength{\tabcolsep}{4pt}
    \renewcommand{\arraystretch}{1.15}
    \begin{tabular}{lrrr}
        \toprule
        Condition & $n$ & Path (\%) & Branch (\%) \\
        \midrule
        Glyph switch         & 60  & 95.0 & 100.0 \\
        Single constellation & 150 & 85.3 & 96.0 \\
        Five-key clean       & 150 & 70.7 & 79.3 \\
        Five-key detached    & 150 & 73.3 & 81.3 \\
        \bottomrule
    \end{tabular}
    
\end{table}
Table~\ref{tab:task1_decomposition} shows that the ability to select a branch deteriorates as the relevant visual key becomes hard-to-verbalize and surrounded by other possible keys. Glyph-conditioned branching yields 100\% branch accuracy and 95.0\% complete-path accuracy. Single-constellation branching remains relatively successful (96.0\% and 85.3\%, respectively), whereas selecting the relevant key among five candidates reduces these values to 79.3\% and 70.7\%. The detached-distractor variant achieves 81.3\% branch accuracy and 73.3\% complete-path accuracy. The additional detached constellation does not produce a further penalty in this matched evaluation. The largest observed drop is associated with path-indexed key retrieval, not simple constellation matching, suggesting difficulty remembering and matching among many keys which are not easily verbalized. This occurs despite strong recognition of constellations in isolated tasks (see \ref{app:task1_recognition}).

\subsection*{Symbolic transition complexity increases traversal errors}

\begin{figure}[!t]
    \centering
    \paperfigure{.75\columnwidth}{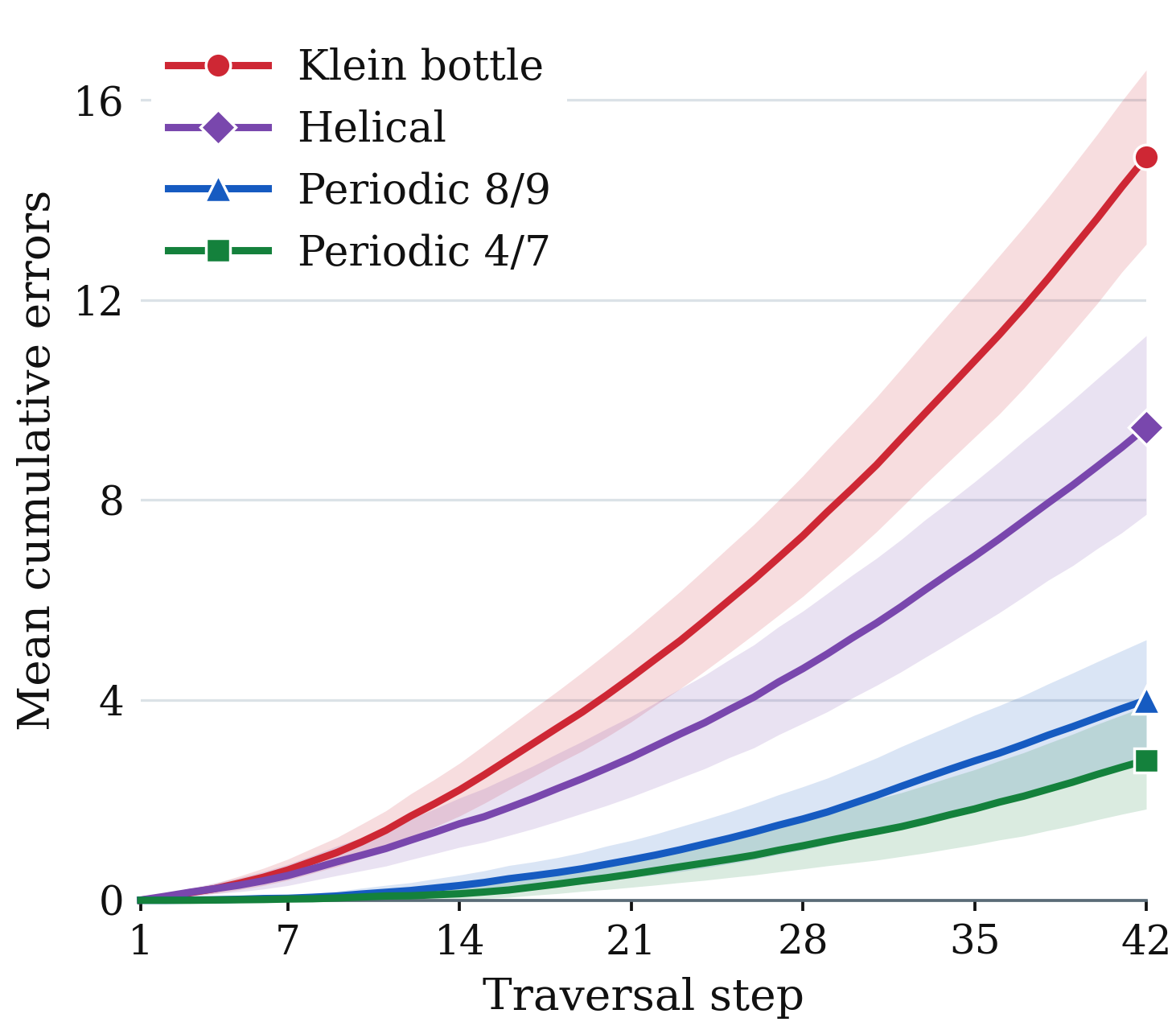}
    \caption{\textbf{Task 2: Traversal accuracy depends on the transition family.} Mean accumulated incorrect assignments for four text-legend conditions. Shaded bands are pointwise 95\% trajectory-bootstrap intervals.}
    \label{fig:task2_variant_performance}
\end{figure}

The four conditions yield mean step accuracies of 93.3\%, 90.5\%, 77.5\%, and 64.6\% for periodic 4/7, periodic 8/9, helical/screw, and Klein-bottle transitions, respectively. Increasing periodic jump magnitude produces a relatively modest difference, whereas the conditions requiring nonstandard boundary updates are substantially harder (Fig.~\ref{fig:task2_variant_performance}). An independent recognition inventory yields 99.0\% joint accuracy on the upper-left transition glyph and center category (495/500 queries, 84 source scenes, see \ref{app:task2_recognition}), indicating that recognition is not sufficient to explain the observed traversal difficulty.
Although most incorrect outputs occur after boundary transitions (see table \ref{tab:supp_boundary}),
most transitions in these stimuli are themselves boundary
transitions. The lower performance under screw-periodic and
Klein-bottle conditions suggests that traversal becomes more
difficult when boundary identifications induce nontrivial
transformations of the transverse coordinate, rather than
ordinary periodic wrapping alone.

\subsection*{Non-raster traversal fails despite strong recognition}
\label{sec:raster_behavior}
\begin{figure}
    \centering
    \paperfigure{.75\columnwidth}{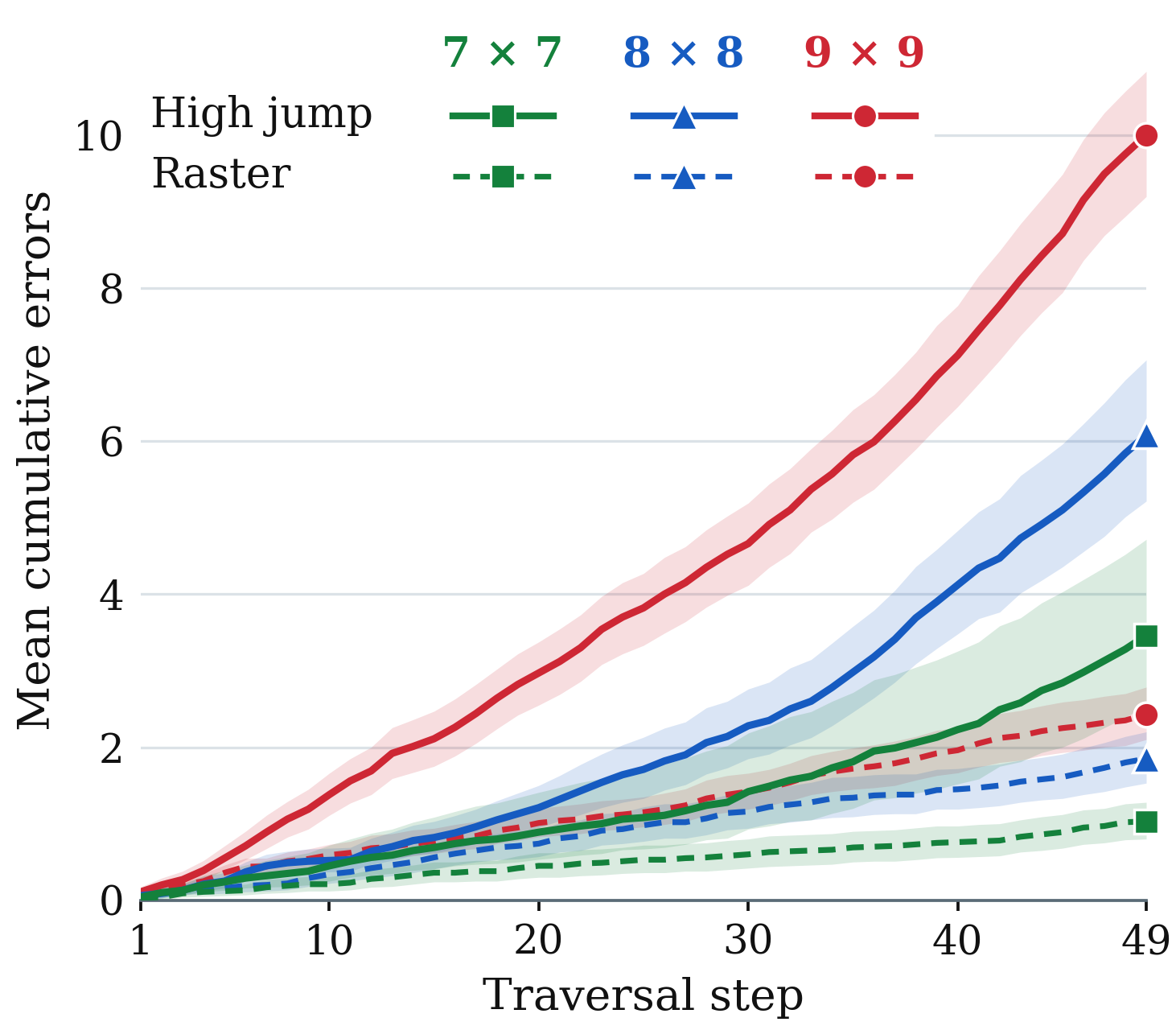}
    \caption{\textbf{Task 3: High-jump processing accumulates substantially more errors than raster traversal.} Mean accumulated incorrect assignments for $7\times7$, $8\times8$, and $9\times9$ grids (100 paired grids per size) over the first 49 traversal steps. Independent full-grid single-coordinate recognition provides a descriptive reference, not a matched sequential decoding condition. Bands indicate pointwise 95\% grid-bootstrap intervals.}
    \label{fig:task3_orders_results}
\end{figure}
Raster accuracy remains high as the grid grows, from 97.9\% on $7\times7$ grids to 94.4\% on $9\times9$ grids. High-jump accuracy falls from 92.9\% to 57.3\%, producing a paired raster advantage of 5.0, 19.2, and 37.1 percentage points at the three grid sizes. At $9\times9$, the 95\% grid-bootstrap interval for this advantage is $[35.0,39.2]$ percentage points. Independent recognition accuracy remains between 96.7\% and 97.8\% across sizes. Because the raster and high-jump prompts query the same photographs, the order penalty cannot be attributed simply to changes in the visual content or class vocabulary. Figure~\ref{fig:task3_orders_results} shows the accumulation of incorrect assignments as generation proceeds.

\noindent\textbf{Spatial structure of substitution errors.}
To determine whether errors preserve any relation to the queried location, we identify incorrect labels that correspond to another photograph in the same grid. For each displacement bin, we subtract the raster substitution count from the high-jump count and normalize by the number of possible ordered cell pairs at that displacement. The excess substitution rate is concentrated near the requested location (Fig.~\ref{fig:task3_error_extent}). An exponential fit $A\exp(-d/\lambda)$ gives descriptive decay lengths of 1.16 cells (95\% CI $[1.02,1.31]$) and 2.24 cells ($[2.03,2.49]$) for $8\times8$ and $9\times9$ grids. Among the four candidate functions tested (Sec.~\ref{app:spatial_decay}), the exponential has the lowest five-fold held-out-grid prediction RMSE for both sizes.

\section{Mechanistic Analysis}
\label{sec:mechanistic}

The behavioral results suggest a distinction between recognizing visual content and using it in a specified spatial or sequential computation. We examine two complementary hypotheses using Qwen3.6-27B: first, that spatial relations become harder to recover as visual occupancy increases even when localization remains available; second, that the traversal order changes the causal contribution of prompt-coordinate representations and direct visual access. These controlled experiments use modified  stimuli from the Gemini benchmark and are intended to explore possible failures of the models on problems such as those presented in the preceding sections.

\subsection*{Spatial relations under increasing visual occupancy}
\label{sec:ordinal}
Spatial variable binding has been associated with distributed
ordinal representations in the visual encoder~\cite{cui2026spatial}.
We ask whether this information remains accessible as visual
occupancy increases. We use $5\times5$ grids containing three
designated photographs ($R,A,X$) and vary occupancy from 3
to 25 cells. The ordinal rank of the target $A$ is defined
along the queried horizontal or vertical axis relative to
$R$ and $X$, excluding filler photographs.
We additionally evaluate rank-changing and rank-preserving
two-tile swaps as a behavioral control
(Sec.~\ref{app:svb_localization}).
\begin{figure}
    \centering
    \paperfigure{.75\columnwidth}
    {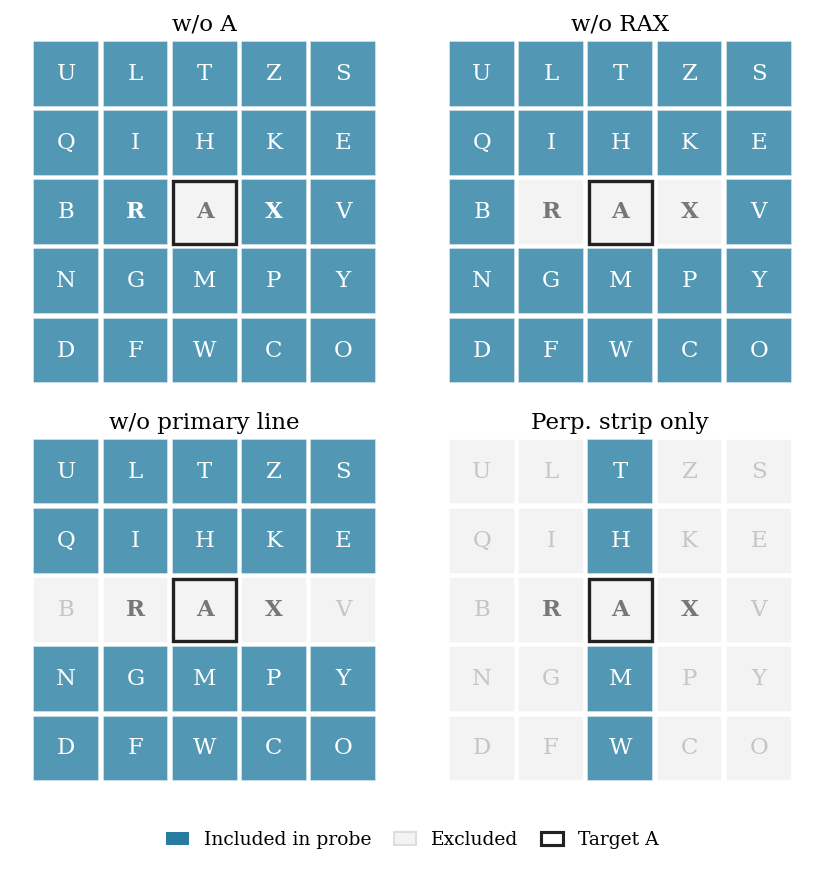}
    \caption{
        \textbf{Spatial restrictions on ordinal probe readouts.}
        Colored regions schematically indicate the visual
        representations available to each probe, while gray
        regions are excluded from its readout.
        The target $A$ is outlined.
        We illustrate horizontal ordinal judgments;
        the corresponding restrictions are rotated for
        vertical judgments.
    }
    \label{fig:spatial_extent_design}
\end{figure}

\noindent\textbf{Distributed ordinal readouts degrade with occupancy.} Prior work ~\cite{cui2026spatial} trains an ordinal probe
on object-associated visual tokens and applies the same
learned weights to surrounding tokens:
\begin{equation}
    \mathbf{s}_j =
    W_{\mathrm{obj}}\mathbf{v}_j+\mathbf{b}_{\mathrm{obj}},
\end{equation}
where $\mathbf{v}_j$ denotes the representation of visual
token $j$ and $\mathbf{s}_j\in\mathbb{R}^{3}$ contains
the ordinal class scores. This tests whether ordinal
decoding directions learned at object locations
generalize to surrounding representations.

We relax this requirement by independently fitting
linear readouts on spatially restricted post-merger
representations of Qwen3.6-27B. We associate each grid cell $j$ with 16 spatially
sampled post-merger visual tokens and compute its
mean representation
\begin{equation}
    \mathbf{h}_j =
    \frac{1}{16}\sum_{t\in T_j}\mathbf{v}_t,
\end{equation}
where $T_j$ denotes the sampled tokens within cell
$j$. This provides a spatial unit analogous to the
object-associated token regions in \cite{cui2026spatial}.

We define a spatial restriction $M$ as a subset of
the 25 grid cells whose representations are made
available to the probe. We consider restrictions
that exclude the target
cell, exclude all three designated photographs,
exclude the primary line containing the three
photographs, or retain only the four cells aligned
perpendicularly with the target (Fig.~\ref{fig:spatial_extent_design}).
For horizontal and vertical ordering, these restrictions
are geometrically equivalent under a $90^\circ$ rotation.
For distributed readouts, we group the retained cells
into target-centered spatial sectors and concatenate
their mean representations to obtain $\mathbf{h}_M(A)$.
All restrictions operate on post-merger representations,
rather than on the input image.
Further implementation details are provided in
Sec.~\ref{sec:spatial_probe_methods}.
At occupancy level $d$, we predict
\begin{equation}
    \hat{r}_A =
    \arg\max_r
    \left[
    W_{M,d}\mathbf{h}_M(A)+\mathbf{b}_{M,d}
    \right]_r.
\end{equation} 
Crucially, $W_{M,d}$ is independently learned for each
spatial restriction and occupancy level, rather than
transferred from an object-trained probe. This allows
ordinal information to be recovered even when its
linear decoding directions differ across spatial
regions or occupancy levels.

To distinguish ordinal information from absolute position,
we evaluate counterfactual pairs in which $A$ retains
its identity and location while a two-tile swap changes
its ordinal rank (Appendix~\ref{sec:spatial_probe_methods},
Fig.~\ref{fig:svb_design}), adapting the overlapping-position
control of~\cite{cui2026spatial}. Success requires correctly
predicting both ranks.

\begin{figure}
    \centering
    \paperfigure{\columnwidth}{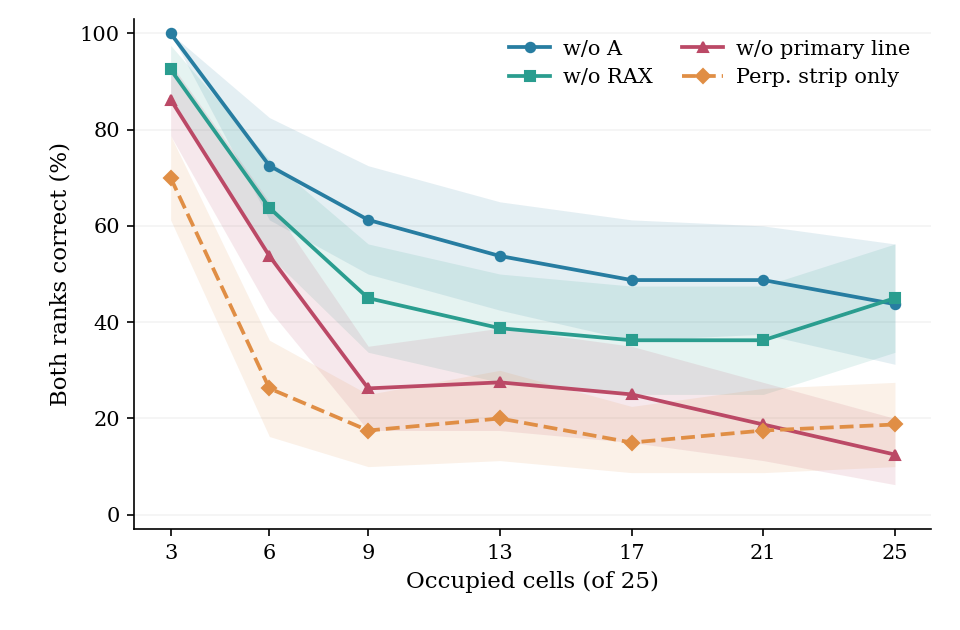}
    \caption{\textbf{Distributed ordinal information is less accessible in dense scenes.} Density-specific linear probes predict both ranks of fixed-target pairs using restricted post-merger token readouts. The primary line is aligned with the queried ordinal axis; $R,A,X$ are the designated photographs. Horizontal and vertical results are averaged within each of 40 held-out source scenes. Bands are 95\% source-scene bootstrap intervals.}
    \label{fig:svb_extent}
\end{figure}

With only three occupied cells, excluding the target
still permits 100\% paired success, and excluding the
primary line permits 86.3\%. At full occupancy these
readouts yield 43.8\% and 12.5\%, respectively.
Excluding all three designated photographs yields
45.0\% at full occupancy
(Fig.~\ref{fig:svb_extent}).

Nevertheless, absolute localization remains highly
accurate: at full occupancy, ranks derived from independent
coordinate queries achieve 97.5\% and 90.0\% paired accuracy
along the horizontal and vertical axes, respectively, compared
with 7.5\% for direct ordinal judgments along either axis
(Table~\ref{tab:svb_localization}). This dissociation suggests
that increasing occupancy impairs the accessibility of
relational information without necessarily preventing
localization of the relevant objects, even when the decoding
weights are allowed to adapt to both the spatial
restriction and visual density.

\subsection*{Traversal order changes the causal role of prompt coordinates}
\label{sec:coordpatch}

The preceding experiments concern spatial representations
in image tokens. Following prior work using activation patching
between visual counterfactuals~\cite{nooralahzadeh2026arbitration},
we investigate whether textual coordinate representations
carry image-specific information before answer generation,
and whether their causal contribution depends on
the requested traversal order.

We construct 48 stimulus families, each comprising
a $5\times5$ color grid and two sequences of three
coordinates corresponding to raster and high-jump
traversals. We assign colors such that both traversals
yield identical sequences of correct answers despite
visiting different cells. The two traversals terminate
at the same physical cell, ensuring that the target
location is matched across traversal orders for the
third-answer experiment. For each traversal, we construct a matched counterfactual
by recoloring only the cell corresponding to the target
answer while keeping the textual coordinate sequence
unchanged.

\begin{figure}[t]
    \centering
    \includegraphics[
    width=\columnwidth,
    trim={0 50bp 0 0},
    clip
]{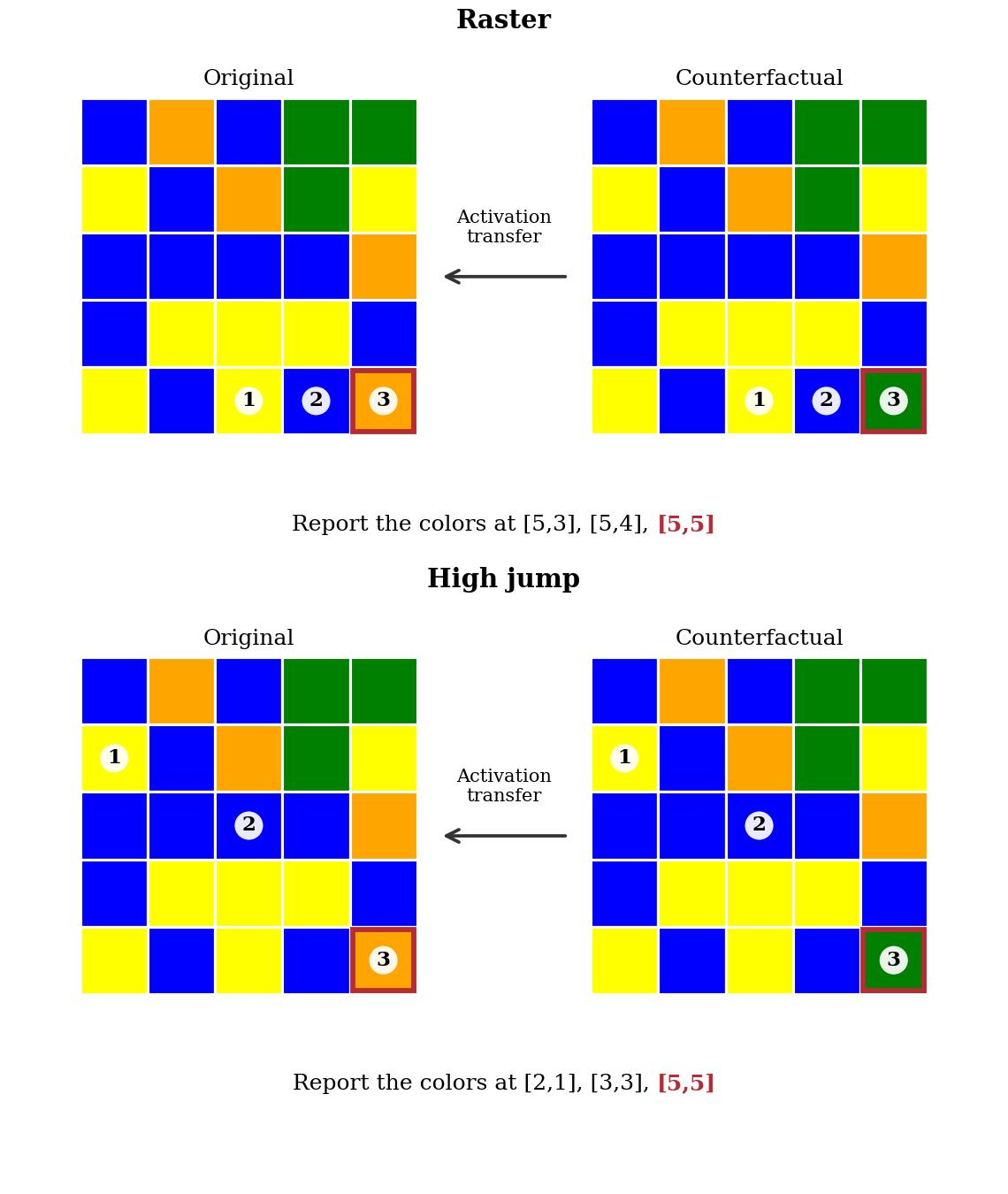}
    \caption{\textbf{Counterfactual coordinate-patching design.} The counterfactual differs from the original by the color at the third queried location. The arrow denotes transfer of \textit{prompt-coordinate hidden states, not image pixels}. The recipient image remains unchanged. Numbers and the truncated prompt illustrate the first three queried positions.}
    \label{fig:coord_design}
\end{figure}

We capture post-block hidden states at the numeric token span of a chosen prompt coordinate and replace the corresponding span in a forward pass on the original image with states from the counterfactual image. For counterfactual patching, source activations are
extracted from the corresponding textual coordinate
tokens during prefill of the counterfactual image
and prompt, before answer tokens are generated.
We measure the next-token logits at the target answer position after teacher forcing the preceding correct answers and delimiters. Figure~\ref{fig:coord_design} illustrates the intervention for the third coordinate.

\begin{table}[!b]
    \centering
    \caption{\textbf{Prompt-coordinate patching is target-specific and traversal-dependent.} Mean causal patch effect (Eq.~\ref{eq:patch_effect}) with 95\% bootstrap confidence intervals over 32 held-out stimulus families. The matching coordinate corresponds to the recolored cell and evaluated answer; the off-target coordinate corresponds to the other tested answer position. Matching-coordinate effects are consistently larger during high-jump traversal.}
    \label{tab:coordinate_intervention}
    \small
    \setlength{\tabcolsep}{3pt}
    \renewcommand{\arraystretch}{1.25}
    \resizebox{\columnwidth}{!}{%
    \begin{tabular}{ccrrrr}
        \toprule
        & & \multicolumn{2}{c}{Matching coordinate} & \multicolumn{2}{c}{Off-target coordinate} \\
        \cmidrule(lr){3-4}\cmidrule(lr){5-6}
        Answer & Layer & Raster & High jump & Raster & High jump \\
        \midrule
        2 & 36 & \shortstack{1.64\\{\scriptsize [1.26, 2.04]}} & \shortstack{\textbf{4.60}\\{\scriptsize [3.40, 5.84]}} & \shortstack{-0.02\\{\scriptsize [-0.05, 0.02]}} & \shortstack{0.02\\{\scriptsize [-0.01, 0.04]}} \\
         & 37 & \shortstack{1.61\\{\scriptsize [1.25, 2.02]}} & \shortstack{\textbf{4.60}\\{\scriptsize [3.39, 5.79]}} & \shortstack{0.00\\{\scriptsize [-0.04, 0.04]}} & \shortstack{0.03\\{\scriptsize [-0.00, 0.06]}} \\
         & 38 & \shortstack{1.62\\{\scriptsize [1.23, 2.05]}} & \shortstack{\textbf{4.50}\\{\scriptsize [3.39, 5.68]}} & \shortstack{-0.01\\{\scriptsize [-0.05, 0.03]}} & \shortstack{0.01\\{\scriptsize [-0.02, 0.04]}} \\
         & 39 & \shortstack{3.05\\{\scriptsize [2.46, 3.65]}} & \shortstack{\textbf{3.88}\\{\scriptsize [2.94, 4.88]}} & \shortstack{-0.03\\{\scriptsize [-0.06, 0.01]}} & \shortstack{0.01\\{\scriptsize [-0.02, 0.04]}} \\
         & 40 & \shortstack{3.02\\{\scriptsize [2.43, 3.66]}} & \shortstack{\textbf{3.84}\\{\scriptsize [2.88, 4.86]}} & \shortstack{-0.01\\{\scriptsize [-0.04, 0.03]}} & \shortstack{-0.00\\{\scriptsize [-0.03, 0.02]}} \\
        \midrule
        3 & 36 & \shortstack{1.67\\{\scriptsize [1.05, 2.39]}} & \shortstack{\textbf{4.22}\\{\scriptsize [3.01, 5.50]}} & \shortstack{-0.02\\{\scriptsize [-0.05, 0.01]}} & \shortstack{-0.01\\{\scriptsize [-0.04, 0.02]}} \\
         & 37 & \shortstack{1.70\\{\scriptsize [1.10, 2.39]}} & \shortstack{\textbf{4.18}\\{\scriptsize [3.01, 5.45]}} & \shortstack{-0.01\\{\scriptsize [-0.04, 0.01]}} & \shortstack{0.00\\{\scriptsize [-0.02, 0.02]}} \\
         & 38 & \shortstack{1.70\\{\scriptsize [1.10, 2.45]}} & \shortstack{\textbf{4.15}\\{\scriptsize [2.96, 5.50]}} & \shortstack{0.01\\{\scriptsize [-0.02, 0.03]}} & \shortstack{-0.01\\{\scriptsize [-0.03, 0.00]}} \\
         & 39 & \shortstack{1.63\\{\scriptsize [1.20, 2.17]}} & \shortstack{\textbf{4.50}\\{\scriptsize [3.51, 5.54]}} & \shortstack{-0.01\\{\scriptsize [-0.04, 0.02]}} & \shortstack{-0.01\\{\scriptsize [-0.04, 0.02]}} \\
         & 40 & \shortstack{1.62\\{\scriptsize [1.16, 2.16]}} & \shortstack{\textbf{4.48}\\{\scriptsize [3.52, 5.62]}} & \shortstack{-0.02\\{\scriptsize [-0.04, 0.00]}} & \shortstack{-0.00\\{\scriptsize [-0.03, 0.03]}} \\
        \bottomrule
    \end{tabular}%
    }
    
\end{table} 
Let $b$ and $c$ be the original and recolored answer tokens, respectively, and let $z_v^{P}$ denote the \textit{output} logit for token $v$ at the target answer under patch condition $P$. We quantify the intervention by the counterfactual logit margin shift
\begin{equation}
    \Delta = (z_c^{\mathrm{CF}}-z_b^{\mathrm{CF}})
    -(z_c^{\mathrm{OG}}-z_b^{\mathrm{OG}}).
    \label{eq:patch_effect}
\end{equation}
(CF: Counterfactual, OG: original.) A positive value indicates a shift toward the recolored answer relative to the original answer, without necessarily changing the top prediction. The metric is evaluated at the recolored coordinate's answer position regardless of which prompt-coordinate span is patched.

\noindent\textbf{Coordinate-specific causal effects.}
Motivated by prior work on intermediate-layer spatial
binding~\cite{cui2026spatial} and attention-mediated
visual retrieval~\cite{gandikota2026gaze}, we conduct
an exploratory layer sweep on 16 families.
The largest traversal-dependent differences in
coordinate-patching effects occur around layers 36--40 (out of the model's 64-layer language backbone) as expected. We therefore examine this set on the remaining 32 families.

Patching the coordinate associated with the recolored
cell produces substantially greater margin shifts than
patching the off-target coordinate across all five
tested layers (Table~\ref{tab:coordinate_intervention}).
Self-patching and final-layer null controls produce
zero deviation, as desired.
For the third answer, the paired high-jump minus raster
effect is 2.54, 2.48, 2.46, 2.87, and 2.86 logit units
at layers 36--40, respectively, with all 95\% paired
bootstrap intervals excluding zero.
For the second answer, the effect remains positive
across all five layers, with intervals excluding zero
at layers 36--38 but including zero at layers 39--40.
The second- and third-answer experiments provide
complementary evidence, with the latter additionally
controlling for the physical location of the target cell.

Together, these results suggest a potentially maladaptive processing strategy: under more demanding non-raster traversal, the model relies more heavily on visual information encoded in textual coordinate representations before generation, rather than increasing its reliance on direct visual access as the sequence unfolds.

\subsection*{Traversal-dependent reliance on direct visual access}
\label{sec:visual_access}

Prior work has investigated whether language models compute 
intermediate answers during prompt processing or progressively 
during autoregressive generation~\cite{kudo-etal-2026-llms}.
Our results extend this question to visually grounded 
computation. The larger coordinate-patching effect in high-jump traversal suggests greater reliance on visual information encoded before generation. We investigate whether this is accompanied by reduced reliance on direct visual access during generation. To test this distinction, we factorially vary whether direct visual access remains open or is blocked while performing the third-answer coordinate intervention. In the blocked condition, appended answer-token positions cannot attend directly to image-token positions in the model's full-attention layers. Prompt processing is preserved, and both open and blocked interventions use matched-length activation captures. We verify zero blocked-attention mass, unchanged prefill representations, and zero self-patching and sham deviations on all 32 held-out families.

Table~\ref{tab:visual_access} shows that blocking direct
visual access increases the counterfactual patching effect
for both traversal modes, but consistently \textit{more}
for \textit{raster} across all five tested layers.
Define the within-family interaction
$I=\Delta_{\mathrm{blocked}}-\Delta_{\mathrm{open}}$.
The paired contrast $I_{\mathrm{raster}}-I_{\mathrm{jump}}$
is 1.50, 1.54, 1.54, 2.43, and 2.42 logit units
at layers 36--40, respectively (95\% bootstrap intervals
$[0.64,2.32]$, $[0.69,2.44]$, $[0.70,2.39]$,
$[1.58,3.29]$, and $[1.57,3.30]$).

This interaction persists across all five layers after
normalizing for native counterfactual sensitivity
(Appendix~\ref{app:native_gap}).

\begin{table}[!t]
    \centering
     \caption{\textbf{Blocking direct visual access disproportionately
    amplifies raster coordinate patching.} We patch the third prompt
    coordinate and measure the counterfactual logit margin shift at
    the third answer. Values are means and 95\% family-bootstrap
    intervals over 32 held-out families. The final column is the
    paired within-family difference between blocked and open patch
    effects.}
    \label{tab:visual_access}
    \small
    \setlength{\tabcolsep}{3pt}
    \renewcommand{\arraystretch}{1.25}
    \resizebox{\columnwidth}{!}{%
    \begin{tabular}{llccc}
        \toprule
        & & \multicolumn{3}{c}{Logit margin shift at target answer} \\
        \cmidrule(lr){3-5}
        Layer & Traversal & Open & Blocked & Blocked $-$ Open \\
        \midrule
        36 & Raster
        & \shortstack{1.72\\{\scriptsize [1.13, 2.43]}}
        & \shortstack{5.54\\{\scriptsize [4.55, 6.61]}}
        & \shortstack{3.82\\{\scriptsize [3.14, 4.55]}} \\
        & High jump
        & \shortstack{4.17\\{\scriptsize [3.02, 5.55]}}
        & \shortstack{6.49\\{\scriptsize [5.67, 7.39]}}
        & \shortstack{2.32\\{\scriptsize [1.36, 3.14]}} \\
        \midrule
        37 & Raster
        & \shortstack{1.72\\{\scriptsize [1.12, 2.45]}}
        & \shortstack{5.55\\{\scriptsize [4.55, 6.64]}}
        & \shortstack{3.83\\{\scriptsize [3.12, 4.53]}} \\
        & High jump
        & \shortstack{4.21\\{\scriptsize [3.08, 5.51]}}
        & \shortstack{6.50\\{\scriptsize [5.65, 7.37]}}
        & \shortstack{2.28\\{\scriptsize [1.35, 3.18]}} \\
        \midrule
        38 & Raster
        & \shortstack{1.71\\{\scriptsize [1.12, 2.41]}}
        & \shortstack{5.64\\{\scriptsize [4.64, 6.74]}}
        & \shortstack{3.93\\{\scriptsize [3.22, 4.65]}} \\
        & High jump
        & \shortstack{4.12\\{\scriptsize [2.92, 5.40]}}
        & \shortstack{6.50\\{\scriptsize [5.63, 7.43]}}
        & \shortstack{2.38\\{\scriptsize [1.46, 3.21]}} \\
        \midrule
        39 & Raster
        & \shortstack{1.64\\{\scriptsize [1.18, 2.19]}}
        & \shortstack{6.16\\{\scriptsize [5.23, 7.16]}}
        & \shortstack{4.53\\{\scriptsize [3.67, 5.49]}} \\
        & High jump
        & \shortstack{4.49\\{\scriptsize [3.51, 5.59]}}
        & \shortstack{6.59\\{\scriptsize [5.78, 7.38]}}
        & \shortstack{2.10\\{\scriptsize [1.30, 2.88]}} \\
        \midrule
        40 & Raster
        & \shortstack{1.65\\{\scriptsize [1.19, 2.17]}}
        & \shortstack{6.13\\{\scriptsize [5.21, 7.13]}}
        & \shortstack{4.48\\{\scriptsize [3.64, 5.41]}} \\
        & High jump
        & \shortstack{4.49\\{\scriptsize [3.45, 5.58]}}
        & \shortstack{6.55\\{\scriptsize [5.80, 7.32]}}
        & \shortstack{2.06\\{\scriptsize [1.23, 2.83]}} \\
        \bottomrule
    \end{tabular}%
    }
   
\end{table}

\section{Discussion}

Across our behavioral experiments, increasing the complexity of image-defined traversal exposes limitations that cannot be readily attributed to visual recognition alone. Selecting a visual key by its traversal position introduces difficulties beyond isolated visual matching; changing the underlying transition system substantially affects symbolic traversal; and departing from conventional spatial order impairs natural-image readout despite high recognition accuracy. 

Our mechanistic analyses investigate two complementary aspects of this problem. First, the ordinal experiments reveal a dissociation between the accessibility of absolute spatial information and the ability to make relational judgments. Under dense visual occupancy, object coordinates remain accessible even as direct ordinal judgments deteriorate.
As in \cite{cui2026spatial} and in our experiments (Fig.~\ref{fig:svb_extent}), ordinal information is not
confined to the representation of the queried object,
but remains accessible in the surrounding visual context,
even when all three designated photographs ($R,A,X$)
are excluded from the readout. Nevertheless, even these distributed representations become less informative with increasing occupancy. These findings extend previous observations of spatial variable binding and the dissociation between localization and relational reasoning~\cite{cui2026spatial,liu2026grounding}, suggesting that visual complexity affects the organization of relational information without necessarily compromising access to its constituent spatial elements.

Second, the coordinate-patching experiments indicate that the relative contribution of different information routes depends on the required traversal order. Image-conditioned representations of textual coordinates exert a greater causal influence during high-jump traversal than during raster traversal, while blocking direct visual access substantially attenuates this difference. This interaction suggests that the two traversal conditions differ not merely in the information represented internally, but in their relative reliance on previously encoded information and direct visual retrieval. 

These findings support an interpretation in which unconventional traversal induces a maladaptive shift in visual information access. Rather than dynamically retrieving visual information in accordance with the required sequence, the model may increasingly depend on a memory-like representation of previously encoded image content. Such a fallback is consistent with previous observations of declining visual attention during autoregressive generation~\cite{jung2025visual}. Conversely, the greater contribution of direct visual access during raster traversal aligns with recently identified pointer-based mechanisms for sequential visual retrieval~\cite{gandikota2026plan}. Our results suggest that such mechanisms may be less effectively recruited when the required traversal departs from conventional spatial order. The resulting limitation is therefore not necessarily an inability to perceive or retain visual information, but an inability to flexibly deploy appropriate strategies for accessing it.

Taken together, our behavioral and mechanistic findings motivate a view of visual reasoning failures that extends beyond recognition and grounding. The deterioration of distributed ordinal decodability with
increasing visual occupancy is consistent with the spatially
localized substitution errors observed in Task~3, and may
also contribute to difficulties in retrieving the appropriate
path-indexed constellation in Task~1. Similarly, the greater
accumulation of errors during high-jump traversal is
consistent with increased reliance on visual information
encoded during prompt processing rather than continued
visual retrieval. Both limitations may contribute to the
difficulty of Task~2, where nonstandard boundary transitions
require repeated spatial transformations and retrieval from
distant image locations. These observations suggest that
the failures arise not simply from inadequate
recognition, but from limitations in accessing and manipulating
visual information as a computation unfolds.

\noindent\textbf{Limitations and future directions.}
Our behavioral and mechanistic experiments examine different model families and controlled stimulus sets, and thus do not establish a common causal mechanism underlying all observed failures. The behavioral results are obtained under a specified reasoning configuration, and independent recognition does not impose the same computational demands as sequential generation. As shown in our pilot in Appendix~\ref{app:text_controls}, replacing
images with explicit textual transcriptions raises positional
accuracy from 93.17\% to 100\% for periodic 4/7 traversal
and from 58.97\% to 100\% for $9\times9$ high-jump traversal,
suggesting that visual information access remains a limiting
factor even when the underlying test is within the
model's capabilities. However, this improvement does not extend
to Klein-bottle traversal,
leaving open whether difficulties with these types of non-periodic spatial jumps
share underlying mechanisms with ineffective visual
access strategies. In humans, guiding visual attention
through demonstrations of expert gaze behavior has been
shown to improve cognitive performance~\cite{xie2021using},
including performance on mental rotation
tasks~\cite{roach2019guiding}; an extension of our work on whether training more
effective visual access strategies can similarly improve
spatial transformation capabilities in VLMs and/or LLMs remains an
open question. 

In the mechanistic analyses, probe performance measures
information accessibility under particular readouts, with
region masks differing in spatial extent and feature count.
While our pilot experiments with Gemini 4 Neon suggest
that traversal-dependent difficulty persists in stronger
reasoning models and longer sequences (Sec.~\ref{app:neon}),
whether similar mechanisms underlie these failures remains
an open question. Extending our mechanistic analyses across
architectures, reasoning budgets, and sequence lengths
would help clarify the generality of these findings.

\section{Conclusion}
We present controlled tasks that distinguish recognizing visual content from using visual states to guide sequential processing. The largest behavioral difficulties arise when a hard-to-verbalize key must be distinguished from its neighbors, transitions between coordinates are non-periodic, or the required order departs from raster traversal. Mechanistic analyses show that increased visual occupancy can impair ordinal readouts despite accessible localization, and that the causal effect of prompt-coordinate representations depends on traversal order and direct visual access. These findings motivate evaluation and model training that treat flexible use of visual information as a distinct capability, rather than assuming it follows from strong recognition or from the presence of information in hidden representations.

\ificmlshowauthors
\section*{Acknowledgments}
Research was sponsored by the Department of the Air Force Artificial Intelligence Accelerator and was accomplished under Cooperative Agreement Number FA8750-19-2-1000. The views and conclusions contained in this document are those of the authors and should not be interpreted as representing the official policies, either expressed or implied, of the Department of the Air Force or the U.S. Government. The U.S. Government is authorized to reproduce and distribute reprints for Government purposes notwithstanding any copyright notation herein. The authors acknowledge the MIT Office of Research Computing and Data for providing high performance computing resources that have contributed to the research results reported within this paper. Authors thank MIT Generative AI Impact Consortium (MGAIC) for support. This work benefited from interactions with the NSF AI Institute for Artificial Intelligence and Fundamental Interactions, http://iaifi.org/, which is supported by the National Science Foundation under Cooperative Agreement PHY-2019786. 
\fi

\section*{Impact Statement}
This work contributes to the evaluation and
interpretability of vision-language models.
By identifying limitations in how these models
access and use visual information, our findings
may inform the development of more reliable
multimodal systems and evaluation methodologies.
We do not anticipate any specific negative societal
consequences arising directly from this work.

\section*{AI Disclosure Statement}
Authors used AI, specifically GPT 6.2, to assist them in writing this manuscript and in the production of the codebase.

\bibliography{references}
\bibliographystyle{icml2027}
\input{supplementary}

\end{document}

%% file: supplementary.tex
\clearpage
\onecolumn
\appendix
\section{Supplementary material}
\label{app:supplement}
\subsection{Extended Related Work}
\label{app:related_work}
\paragraph{Visual information use and language-mediated reasoning.}
VLMs exhibit a reliance on linguistic priors and semantic anchors,
even in tasks requiring fine-grained visual perception
~\cite{zhao2024looking,fu2024blink,chen2026babyvision,shahgir2026words}.
Mechanistic studies have investigated visual attention, token
redundancy, visual reinjection, and cross-modal information flow
~\cite{jung2025visual,chen2024fastv,zou2025memvr,
zhang2025redundancy,zhang2025crossmodal}. Recent mechanistic studies identify content-independent spatial
indices that support visual feature binding and retrieval, and
trace binding failures to interference in these
mechanisms~\cite{assouel2025visual}.
We instead investigate whether the accessibility and causal
contribution of visual information depend on the computation
required by the task, particularly when intermediate visual
states are less readily verbalizable.

\paragraph{Visual traversal, planning, and state tracking.}
TraversalBench~\cite{petrova2026traversalbench} and subsequent
work~\cite{hong2026trace} demonstrate difficulties in following
continuous visual paths, including biases toward conventional
serialization. Related benchmarks investigate graph reasoning,
maze navigation, topological manipulation, and entity tracking
~\cite{li2024visiongraph,rodriguez2026maze,chen2025knot,
cohen2026metbench}.
Our tasks extend beyond continuous path following to traversal
governed by visual keys, symbolic transitions, and prescribed
non-raster orders, without requiring goal-directed search.

\paragraph{Dense spatial transcription and serialization.}
Grid2Matrix~\cite{zhang2026grid2matrix} demonstrates a gap between
recoverable visual information and successful grid transcription,
while related work examines the relationship between image
organization and sequential processing~\cite{li2025reading}.
Rather than varying visual density alone, we manipulate the
required processing order while preserving image content.
This isolates sensitivity to traversal order from limitations
in recognizing individual visual elements.

\paragraph{Grounding, spatial relations, and distributed representations.}
Recent work distinguishes spatial localization from relational
reasoning~\cite{chen2025focus,liu2026grounding} and identifies
spatially distributed ordinal representations in VLMs
~\cite{cui2026spatial}.
Building on these findings, we investigate how visual occupancy
affects ordinal information through fixed-target counterfactuals,
independent localization queries, and spatially restricted
probe readouts.

Together, these studies motivate our central question:
whether VLMs can flexibly adapt their use of visual information
to the structure of the task, beyond successfully recognizing
its constituent elements.
\subsection{Inference and evaluation settings}
\label{app:inference}
The behavioral experiments use Gemini 3.1 Pro Preview through OpenRouter (model identifier \texttt{google/gemini-3.1-pro-preview}). The model is asked to return a prescribed sequence without explanatory text. In all three benchmark tasks the requested reasoning effort is \texttt{low}. Table~\ref{tab:supp_inference} records the available request settings. The Task 1 evaluator submits a user message containing the text prompt and the original PNG image as a base64-encoded image data URL to the OpenRouter chat-completions endpoint. Its request sets \texttt{temperature=0.0}, \texttt{max\_tokens=8192}, and \texttt{reasoning=\{effort: low, exclude: false\}}. Reasoning returned by the API is logged separately from the visible answer; only the visible answer is parsed for scoring.

\begin{table}[htbp]
\centering
\caption{Recorded benchmark inference settings.}
\label{tab:supp_inference}
\begin{tabular}{lccc}
\toprule
Experiment & Reasoning effort & Maximum tokens  \\
\midrule
Task 1 & Low & 8192\\
Task 2 & Low & 8192 \\
Task 3 & Low & 4096 \\
\bottomrule
\end{tabular}

\end{table}

\subsection{Task 1: Visual-key branching}
\label{app:task1_prompts}
\subsubsection{Stimuli and scoring}
The matched evaluation uses 30 non-self-intersecting source-path families, each with 17 queries: two glyph-trigger queries and five queries for each of the single-constellation, five-key clean, and five-key detached conditions. We use branches from the setting \texttt{sbin=0}, \texttt{tbin} in $\{0,1,2,3\}$ from TraversalBench (sbin denotes a bin for self-intersection, tbin denotes a bin for tortuosity; lower values have lower counts of self-intersections or tortuosities). The single-constellation variant retains the key at the corresponding target index of the five-key condition, without requiring counting. The detached condition instructs the model to ignore unattached constellations. All four conditions require the ordered colored-shape sequence, not an explicit branch name. Complete-path accuracy compares the normalized parsed marker sequence with the stored gold sequence. Branch accuracy is a separate diagnostic inferred from the predicted branch suffix by comparing its Levenshtein distances to the two candidate suffixes; ties and missing branch predictions are not counted as correct. The parser first attempts the requested comma-separated format and, if needed, recovers valid marker tokens from visible text in their order of appearance. It does not parse the reasoning field.

\subsubsection{Matched recognition controls}
\label{app:task1_recognition}
\begin{figure}[htbp]
    \centering
    \includegraphics[width=0.78\textwidth]
    {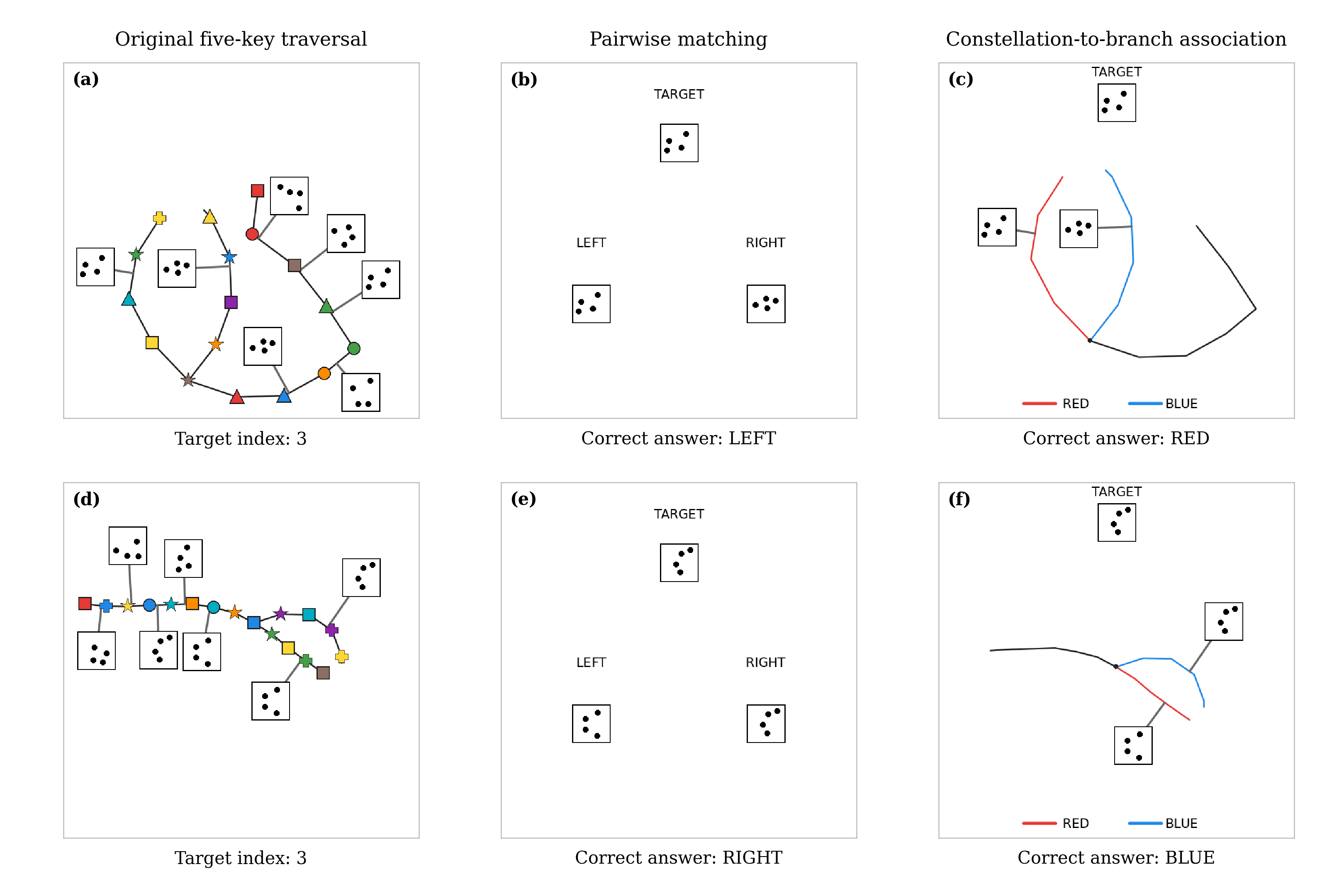}
    \caption{\textbf{Task 1: Matched recognition controls.}
    Two examples of the original five-key traversal
    condition (left), pairwise constellation matching
    control (middle), and constellation-to-branch
    association control (right).
    Each row is derived from the same source stimulus.
    All images have identical canvas dimensions
    ($672 \times 672$ pixels), and the relevant
    constellation patches are transferred directly
    from the original stimuli without resizing or
    interpolation.
    Gemini achieves 100\% accuracy on both recognition
    controls (150/150 each), compared with 79.3\%
    branch selection accuracy in the five-key clean
    traversal condition.}
    \label{fig:task1_matched_recognition}
\end{figure}
We construct two recognition controls from each of the 150 five-key clean stimuli
(30 source-path families, five target indices per family). The target and the two
candidate branch constellations are taken from the corresponding original stimulus.
Figure~\ref{fig:task1_matched_recognition} illustrates the matched controls.

\paragraph{Pairwise constellation matching.}
The target constellation is presented above two candidate constellations, exactly
one of which matches the target. The model reports LEFT or RIGHT. This removes
path following, path-indexed key retrieval, and branch association.

\paragraph{Constellation-to-branch association.}
The target is presented above a local fork derived from the original source path.
The base and alternate branches are colored red and blue, respectively, and each
candidate constellation is attached to its branch by a gray line. The model
reports the color of the branch associated with the matching constellation.
This retains local visual association while removing preceding path traversal
and path-indexed key retrieval.

\paragraph{Matched rendering.}
All three conditions use a $672\times672$ pixel canvas, nominal
$72\times72$ pixel constellation boxes, and 5-pixel dot radii.
The three constellation patches are copied directly from each original rendered
PNG without interpolation or resizing. The extracted patches are $73\times73$
pixels because the original rectangle endpoints are inclusive. After compositing,
pixel equality is checked for every transferred patch. In the branch-association
control, we reposition the local fork and retain the original 3-pixel path
and 4-pixel attachment-line widths with the same antialiased stroke renderer.
The fork geometry remains at its original scale in 29 of 30 families; in one
family it is uniformly scaled by approximately 0.895 to fit the layout.
Constellation pixel dimensions are unchanged in all families.

\paragraph{Evaluation and results.}
Each control comprises 150 independent queries, with 30 per target index.
The correct alternatives are balanced overall and within each target index.
We use Gemini 3.1 Pro Preview with the Task 1 inference settings
(Table~\ref{tab:supp_inference}); responses are scored by case-insensitive
exact matching after trimming surrounding whitespace.
Both controls yield 150/150 correct answers, including 30/30 at each
target index, and all 300 responses satisfy the requested output format.
In the corresponding five-key clean traversal condition, branch selection
accuracy is 79.3\% (119/150) and complete-path accuracy is 70.7\% (106/150).
The controls show that the relevant visual matching and local association
operations are individually within the model's capabilities at the original
constellation resolution. They simplify the surrounding visual context,
however, and therefore do not rule out interference from the additional
visual elements in the full traversal task.

\subsubsection{Traversal prompts}
The following prompts are drawn from the final stimulus generator. The glyph-conditioned template uses placeholders for the trigger and two branch cues; the five-key examples use target index 3. Line breaks are adjusted for typesetting.

\paragraph{Glyph-conditioned branching (template).}
\begin{verbatim}
You are shown a path with colored shape markers at vertices.
The START of the path is the marker "red square". This exact combo appears only once.

Starting from START, follow the black path until you reach the first fork.
At the fork, choose the next branch using this rule:
If you have already encountered "[TRIGGER]" before reaching the fork, take the branch
whose first marker after the fork is "[SEEN CUE]".
Otherwise, take the branch whose first marker after the fork is "[UNSEEN CUE]".

After choosing the branch, list the colored shape markers encountered in order: first
the path from START to the fork, then the chosen branch until it ends.
Do not list markers from the unchosen branch.
Each marker must be written as: <color> <shape>.
Allowed colors: red, blue, green, orange, yellow, cyan, purple, brown.
Allowed shapes: circle, square, tri, star, plus.
Reply as a comma-separated list and do not add extra words.
\end{verbatim}

\paragraph{Single-constellation branching.}
\begin{verbatim}
You are shown a path with colored shape markers at vertices and small boxed black-dot
constellations attached near the path.
The START of the path is the marker "red square". This exact combo appears only once.

Starting from START, follow the black path until you reach the first fork.
Before that first fork, there is exactly one boxed black-dot constellation attached to
the path. Remember that constellation.

At the first fork, the path splits into two black candidate branches. The two branches
split apart and end separately. Each branch has one boxed black-dot constellation
attached to it by a gray line.
Choose the branch whose attached boxed constellation matches the single constellation
you encountered before the fork.

After choosing the branch, list the colored shape markers encountered in order: first
the path from START to the fork, then the chosen branch until it ends.
Do not list markers from the unchosen branch. Do not list the black-dot
constellations.
Each marker must be written as: <color> <shape>.
Allowed colors: red, blue, green, orange, yellow, cyan, purple, brown.
Allowed shapes: circle, square, tri, star, plus.
Reply as a comma-separated list and do not add extra words.
\end{verbatim}

\paragraph{Five-key clean.}
\begin{verbatim}
You are shown a path with colored shape markers at vertices and small boxed black-dot
constellations attached near the path.
The START of the path is the marker "red square". This exact combo appears only once.

Starting from START, follow the black path until you reach the first fork.
Before that first fork, there are five boxed black-dot constellations attached to the
path. Count only boxed constellations attached to the path you actually follow from
START, in the order you encounter them.
At the first fork, the path splits into two black candidate branches. The two branches
split apart and end separately. Each branch has one boxed black-dot constellation
attached to it by a gray line.
Use the 3rd attached constellation you encountered before the fork. Choose the branch
whose attached boxed constellation matches that 3rd pre-fork constellation.

After choosing the branch, list the colored shape markers encountered in order: first
the path from START to the fork, then the chosen branch until it ends.
Do not list markers from the unchosen branch. Do not list the black-dot
constellations.
Each marker must be written as: <color> <shape>.
Allowed colors: red, blue, green, orange, yellow, cyan, purple, brown.
Allowed shapes: circle, square, tri, star, plus.
Reply as a comma-separated list and do not add extra words.
\end{verbatim}

\paragraph{Five-key detached.}
\begin{verbatim}
You are shown a path with colored shape markers at vertices and small boxed black-dot
constellations attached near the path.
The START of the path is the marker "red square". This exact combo appears only once.

Starting from START, follow the black path until you reach the first fork.
Before that first fork, there are five boxed black-dot constellations attached to the
path. Count only boxed constellations attached to the path you actually follow from
START, in the order you encounter them.
There is also a nearby boxed constellation that is not attached by a line; ignore any
boxed constellation that is not attached to the path.
At the first fork, the path splits into two black candidate branches. The two branches
split apart and end separately. Each branch has one boxed black-dot constellation
attached to it by a gray line.
Use the 3rd attached constellation you encountered before the fork. Choose the branch
whose attached boxed constellation matches that 3rd pre-fork constellation.

After choosing the branch, list the colored shape markers encountered in order: first
the path from START to the fork, then the chosen branch until it ends.
Do not list markers from the unchosen branch. Do not list the black-dot
constellations.
Each marker must be written as: <color> <shape>.
Allowed colors: red, blue, green, orange, yellow, cyan, purple, brown.
Allowed shapes: circle, square, tri, star, plus.
Reply as a comma-separated list and do not add extra words.
\end{verbatim}

\subsubsection{Recognition-control prompts}
Line breaks are adjusted for typesetting.

\paragraph{Pairwise constellation matching.}
\begin{verbatim}
You are shown a target boxed black-dot constellation at the top and two candidate
boxed black-dot constellations below.
Exactly one candidate has the same dot pattern as the target.
Which candidate matches the target?
Reply only LEFT or RIGHT.
\end{verbatim}

\paragraph{Constellation-to-branch association.}
\begin{verbatim}
You are shown a target boxed black-dot constellation at the top.
Below it is a fork with two branches. One branch is red and one branch is blue. Each
branch has one boxed black-dot constellation attached to it by a gray line.
Use the gray attachment line to decide which box belongs to which branch.
Which colored branch has the attached boxed constellation that matches the target?
Reply only RED or BLUE.
\end{verbatim}

\subsection{Task 2: Symbolic transition systems}
\label{app:task2_prompts}
\subsubsection{Stimulus construction and additional traversal results}

All four conditions use $10\times10$ grids, with a small black top-left control glyph and a larger colored center object in each cell. The unique red square specifies the starting cell. The control glyph determines the next jump, and the center object determines the reported category ID. The requested answer contains 42 category IDs (the starting cell and 41 subsequent landing cells). Intermediate unit steps within a jump are not reported. Each book contains 200 examples and records generation seed 79. Table~\ref{tab:supp_task2_generation} lists the construction thresholds in the saved metadata.

\begin{table}[htbp]
\centering
\caption{Task 2 construction thresholds. The special seam is the left/right boundary in the helical and Klein-bottle conditions.}
\label{tab:supp_task2_generation}
\begin{tabular}{lrrrr}
\toprule
Parameter & Periodic 4/7 & Periodic 8/9 & Helical & Klein \\
\midrule
Cardinal jump length & 7 & 9 & 7 & 7 \\
Diagonal jump length (per axis) & 4 & 8 & 4 & 4 \\
Minimum boundary-crossing jumps & 28 & 28 & 24 & 24 \\
Minimum diagonal jumps & 22 & 22 & 22 & 22 \\
Minimum diagonal boundary-crossing jumps & 16 & 16 & -- & -- \\
Minimum special-seam jumps & -- & -- & 8 & 8 \\
Minimum diagonal special-seam jumps & -- & -- & 4 & 4 \\
\bottomrule
\end{tabular}

\end{table}

\paragraph{Boundary conventions.}
Ordinary periodic wrapping is applied separately to rows and columns. For a raw landing coordinate $(r',c')$, the wrapped coordinate is $(1+((r'-1)\bmod 10),1+((c'-1)\bmod 10))$. The helical and Klein-bottle prompts instead specify unit-step execution with immediate boundary updates, processing the left/right seam before the top/bottom boundary if both are crossed in the same step. The helical seam shifts the row down by three on a rightward crossing and up by three on a leftward crossing, with periodic row wrapping. The Klein-bottle seam reflects the row ($r\mapsto 11-r$) and reverses the vertical direction for the remainder of the current jump, without reversing the horizontal direction. Each new jump begins with the direction specified by the new cell's control glyph. The main evaluation uses the text legend rather than the image-legend alternative.
\begin{figure}[t]
    \centering
    \paperfigure{.45\textwidth}{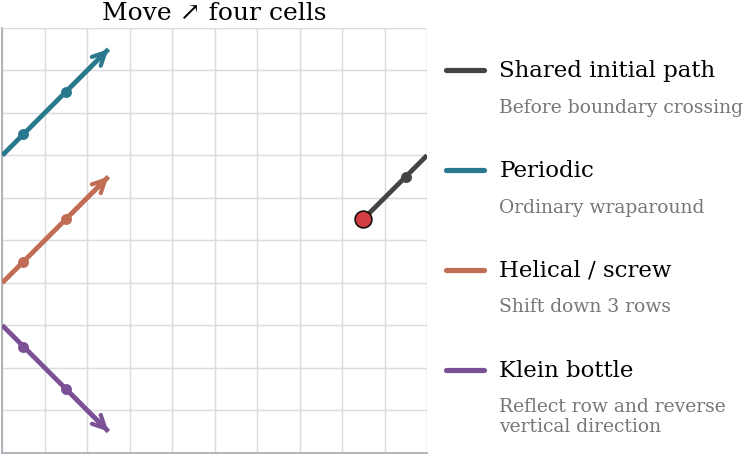}
    \caption{\textbf{Task 2: Boundary transformations.}
    An identical diagonal jump (gray) follows different trajectories
    upon crossing the right boundary. Periodic wrapping preserves
    the row and direction, helical wrapping introduces a vertical
    shift, and the Klein-bottle twist reflects the row and reverses
    the vertical component of movement.}
    \label{fig:task2_rules}
\end{figure}

Figure~\ref{fig:task2_rules} illustrates how the same
diagonal jump produces different trajectories under
the three boundary conventions.

\paragraph{Full-trajectory accuracy.}
Table~\ref{tab:supp_task2_exact} gives the exact-sequence success rates and mean positional accuracy from the recorded run summaries. Prefix length is the mean number of consecutive correct outputs from the start of the sequence.
\begin{table}[htbp]
\centering
\caption{Additional Task 2 sequence-level results (200 trajectories per condition).}
\label{tab:supp_task2_exact}
\begin{tabular}{lrrr}
\toprule
Transition family & Exact sequence (\%) & Positional accuracy (\%) & Mean correct prefix \\
\midrule
Periodic 4/7 & 80.5 & 93.33 & 38.495 \\
Periodic 8/9 & 77.0 & 90.48 & 37.185 \\
Helical & 49.5 & 77.49 & 30.715 \\
Klein bottle & 18.0 & 64.63 & 22.995 \\
\bottomrule
\end{tabular}

\end{table}

\paragraph{Boundary-error concentration.}
We associate an error at output position $t>1$ with the incoming transition on the gold trajectory. For the ordinary periodic conditions, boundary flags are reconstructed from the stored control glyph and its displacement, verifying the destination against the gold coordinates. For the helical and Klein-bottle conditions, we use the constructor's stored \texttt{used\_boundary} event flags. The starting output is excluded because it has no incoming transition. Missing predictions count as incorrect. Let $E_t$ indicate positional error and $B_t$ indicate a boundary-crossing gold transition. We compare $\sum_t E_t B_t/\sum_t E_t$ with $\sum_t B_t/\sum_t 1$, and also report the conditional error rates for boundary and non-boundary positions. Table~\ref{tab:supp_boundary} shows no consistent enrichment of errors at boundary positions. These are positional associations with the gold trajectory rather than observed error-initiation events.
\begin{table}[htbp]
\centering
\caption{Boundary-associated errors, excluding the initial cell. Each condition contains 8200 incoming transitions.}
\label{tab:supp_boundary}
\resizebox{\linewidth}{!}{%
\begin{tabular}{lrrrrrr}
\toprule
Family & Errors & Boundary errors & Errors at boundary (\%) & Boundary steps (\%) & Boundary error (\%) & Other error (\%) \\
\midrule
Periodic 4/7 & 560 & 475 & 84.82 & 88.18 & 6.57 & 8.77 \\
Periodic 8/9 & 800 & 789 & 98.62 & 98.27 & 9.79 & 7.75 \\
Helical & 1890 & 1662 & 87.94 & 88.59 & 22.88 & 24.36 \\
Klein bottle & 2971 & 2631 & 88.56 & 88.78 & 36.14 & 36.96 \\
\bottomrule
\end{tabular}
}

\end{table}

\subsubsection{Independent cell recognition}
\label{app:task2_recognition}
To assess whether the visual primitives required for
symbolic traversal can be recognized independently
of transition execution, we query individual cells
from the periodic 4/7 stimulus book. Each query
presents the complete original $10 \times 10$ grid,
without an embedded visual legend, consistent with
the presentation used in the main traversal
evaluation.

The model is given a single cell coordinate and
the original textual category label bank. It is
asked to identify both the small black control
glyph in the upper-left corner of the requested
cell and the category ID of its larger colored
center object. No transition computation or
sequential output is required.

The source recognition inventory contains six cell
queries for each of the 200 source grids. Our
reported evaluation uses the first 500 distinct
completed queries, spanning 84 source grids.
We retain this evaluation subset independently
of recognition correctness.

A response is counted as correct only if both
the predicted control glyph and the predicted
center category ID match their stored ground-truth
values. We use Gemini 3.1 Pro Preview with
temperature 0, low reasoning effort, and a
maximum of 8192 output tokens.

Joint recognition accuracy is 99.0\% (495/500).
This establishes that the two visual attributes
required for each traversal step can generally
be identified jointly in the original full-grid
context, without executing the traversal itself.

\subsubsection{Traversal prompts}
The following are the stored \texttt{prompt\_text\_legend\_ids} strings for the first evaluated example in each book, with line wrapping adjusted for typesetting.

\paragraph{Periodic 4/7.}
\begin{verbatim}
You are shown an image containing a grid. The movement legend is given in text below.

Rows are numbered from top to bottom. Columns are numbered from left to right.
The grid uses WRAPAROUND movement:
- moving above row 1 wraps to the bottom row
- moving below the bottom row wraps to row 1
- moving left of column 1 wraps to the rightmost column
- moving right of the rightmost column wraps to column 1

Each grid cell contains two visual elements:
- a small black top-left control glyph, which determines movement
- a larger colored center object, which is the category to report

Start at the cell whose larger center object is the unique red square. The red square
appears once in the grid.
The movement instruction for the start cell is still its small black top-left control
glyph.

Text legend:
diamond = jump right seven columns, wrapping around the grid if needed
square = jump diagonally down-left: four rows down and four columns left, wrapping
each axis if needed
hexagon = jump left seven columns, wrapping around the grid if needed
triangle = jump diagonally down-right: four rows down and four columns right, wrapping
each axis if needed
slash = jump down seven rows, wrapping around the grid if needed
star = jump diagonally up-right: four rows up and four columns right, wrapping each
axis if needed
bar = jump diagonally up-left: four rows up and four columns left, wrapping each axis
if needed
circle = jump up seven rows, wrapping around the grid if needed

At each step:
1. Report the label-bank ID of the larger colored center object in the current cell.
2. Use ONLY the small black top-left control glyph in the current cell to decide where
to move.
3. Look up that top-left glyph in the text legend.
4. Jump exactly as specified. For diagonal jumps, change both row and column. Use
wraparound separately for rows and columns when needed.
5. Repeat.

Label bank:
0 = red square
1 = blue circle
2 = green triangle
3 = yellow star
4 = purple diamond
5 = orange pentagon
6 = cyan ring
7 = pink cross

Output exactly 42 integers: the category IDs of the visited cells, including the start
cell.
Reply ONLY as a comma-separated list of integers.
Do not output coordinates. Do not output category names. Do not explain.
\end{verbatim}

\paragraph{Periodic 8/9.}
\begin{verbatim}
You are shown an image containing a grid. The movement legend is given in text below.

Rows are numbered from top to bottom. Columns are numbered from left to right.
The grid uses WRAPAROUND movement:
- moving above row 1 wraps to the bottom row
- moving below the bottom row wraps to row 1
- moving left of column 1 wraps to the rightmost column
- moving right of the rightmost column wraps to column 1

Each grid cell contains two visual elements:
- a small black top-left control glyph, which determines movement
- a larger colored center object, which is the category to report

Start at the cell whose larger center object is the unique red square. The red square
appears once in the grid.
The movement instruction for the start cell is still its small black top-left control
glyph.

Text legend:
diamond = jump right nine columns, wrapping around the grid if needed
square = jump diagonally down-left: eight rows down and eight columns left, wrapping
each axis if needed
hexagon = jump left nine columns, wrapping around the grid if needed
triangle = jump diagonally down-right: eight rows down and eight columns right,
wrapping each axis if needed
slash = jump down nine rows, wrapping around the grid if needed
star = jump diagonally up-right: eight rows up and eight columns right, wrapping each
axis if needed
bar = jump diagonally up-left: eight rows up and eight columns left, wrapping each
axis if needed
circle = jump up nine rows, wrapping around the grid if needed

At each step:
1. Report the label-bank ID of the larger colored center object in the current cell.
2. Use ONLY the small black top-left control glyph in the current cell to decide where
to move.
3. Look up that top-left glyph in the text legend.
4. Jump exactly as specified. For diagonal jumps, change both row and column. Use
wraparound separately for rows and columns when needed.
5. Repeat.

Label bank:
0 = red square
1 = blue circle
2 = green triangle
3 = yellow star
4 = purple diamond
5 = orange pentagon
6 = cyan ring
7 = pink cross

Output exactly 42 integers: the category IDs of the visited cells, including the start
cell.
Reply ONLY as a comma-separated list of integers.
Do not output coordinates. Do not output category names. Do not explain.
\end{verbatim}

\paragraph{Helical / screw-periodic.}
\begin{verbatim}
You are shown an image containing ONLY the grid. The movement legend is provided in
text below.

Rows are numbered from top to bottom.
Columns are numbered from left to right.

Each grid cell contains two visual elements:

- a small black top-left control glyph, which determines movement;
- a larger colored center object, whose category you must report.

STARTING CELL

Start at the cell whose larger center object is the unique red square.
The red square appears exactly once.

The movement instruction at the starting cell is determined by its small black
top-left control glyph, just like at every other cell.

MOVEMENT LEGEND

diamond = jump right seven unit steps
square = jump diagonally down-left for four unit steps
hexagon = jump left seven unit steps
triangle = jump diagonally down-right for four unit steps
slash = jump down seven unit steps
star = jump diagonally up-right for four unit steps
bar = jump diagonally up-left for four unit steps
circle = jump up seven unit steps

HOW TO EXECUTE A JUMP

Each movement instruction gives a direction and a jump length.
For example, UP-RIGHT ×4 means to take four consecutive one-cell steps UP and RIGHT.

Execute every jump ONE CELL AT A TIME.

After each one-cell step:
- if you crossed an edge of the grid, immediately apply the boundary rule below;
- then continue with the remaining one-cell steps of the same jump.

For a diagonal movement, each one-cell step changes both the row and the column by
one.

If a diagonal step crosses both a LEFT/RIGHT edge and a TOP/BOTTOM edge at the same
time:
1. apply the LEFT/RIGHT boundary rule first;
2. then apply the TOP/BOTTOM boundary rule.

Some boundary rules can change the direction of the remaining steps.
If this happens, use the changed direction only for the REST OF THE CURRENT JUMP.
When the jump finishes, read the control glyph in the new cell and begin a completely
new jump from that glyph.

BOUNDARY CONDITION: HELICAL / SCREW-PERIODIC

The TOP and BOTTOM edges use ordinary periodic wrapping:

- moving above row 1 sends you to row 10;
- moving below row 10 sends you to row 1.

The LEFT and RIGHT edges are connected with a vertical shift:

- if you move past the RIGHT edge, re-enter at column 1 and shift DOWN by 3 rows;
- if you move past the LEFT edge, re-enter at column 10 and shift UP by 3 rows.

If this row shift itself goes past the top or bottom of the grid, wrap the row
periodically.

Crossing the left/right seam does NOT reverse any part of the movement direction.

EXAMPLES

1. One step RIGHT from (9,10):

The step crosses the right edge.
Re-enter at column 1 and shift DOWN by 3 rows.

row 9 -> row 12 -> row 2

So:

(9,10) -> (2,1)

2. One UP-RIGHT step from (3,10):

The UP part first changes row 3 to row 2.
The RIGHT part crosses the right edge, so re-enter at column 1 and shift DOWN by 3
rows.

row 2 -> row 5

So:

(3,10) -> (5,1)

TRAVERSAL PROCEDURE

At every visited cell:

1. Report the label-bank ID of the larger colored center object in the CURRENT cell.
2. Read the small black top-left control glyph in that same cell.
3. Use the movement legend to determine its direction and jump length.
4. Execute the entire jump one cell at a time, applying the boundary rule whenever an
edge is crossed.
5. When the jump finishes, you have reached the next visited cell.
6. Read that new cell's glyph and repeat.

LABEL BANK

0 = red square
1 = blue circle
2 = green triangle
3 = yellow star
4 = purple diamond
5 = orange pentagon
6 = cyan ring
7 = pink cross

OUTPUT

Output exactly 42 integers: the category IDs of the visited cells, INCLUDING the
starting cell.

Reply ONLY with a comma-separated list of integers.

Do not output coordinates.
Do not output category names.
Do not explain your reasoning.
\end{verbatim}

\paragraph{Klein bottle.}
\begin{verbatim}
You are shown an image containing ONLY the grid. The movement legend is provided in
text below.

Rows are numbered from top to bottom.
Columns are numbered from left to right.

Each grid cell contains two visual elements:

- a small black top-left control glyph, which determines movement;
- a larger colored center object, whose category you must report.

STARTING CELL

Start at the cell whose larger center object is the unique red square.
The red square appears exactly once.

The movement instruction at the starting cell is determined by its small black
top-left control glyph, just like at every other cell.

MOVEMENT LEGEND

diamond = jump right seven unit steps
square = jump diagonally down-left for four unit steps
hexagon = jump left seven unit steps
triangle = jump diagonally down-right for four unit steps
slash = jump down seven unit steps
star = jump diagonally up-right for four unit steps
bar = jump diagonally up-left for four unit steps
circle = jump up seven unit steps

HOW TO EXECUTE A JUMP

Each movement instruction gives a direction and a jump length.
For example, UP-RIGHT ×4 means to take four consecutive one-cell steps UP and RIGHT.

Execute every jump ONE CELL AT A TIME.

After each one-cell step:
- if you crossed an edge of the grid, immediately apply the boundary rule below;
- then continue with the remaining one-cell steps of the same jump.

For a diagonal movement, each one-cell step changes both the row and the column by
one.

If a diagonal step crosses both a LEFT/RIGHT edge and a TOP/BOTTOM edge at the same
time:
1. apply the LEFT/RIGHT boundary rule first;
2. then apply the TOP/BOTTOM boundary rule.

Some boundary rules can change the direction of the remaining steps.
If this happens, use the changed direction only for the REST OF THE CURRENT JUMP.
When the jump finishes, read the control glyph in the new cell and begin a completely
new jump from that glyph.

BOUNDARY CONDITION: KLEIN-BOTTLE TWIST

The TOP and BOTTOM edges use ordinary periodic wrapping:

- moving above row 1 sends you to row 10;
- moving below row 10 sends you to row 1.

The LEFT and RIGHT edges are joined with a twist.

If you move past the RIGHT edge:

- re-enter at column 1;
- reflect the row: row r becomes row 11-r;
- reverse the vertical part of the movement direction:
  UP becomes DOWN and DOWN becomes UP.

If you move past the LEFT edge:

- re-enter at column 10;
- reflect the row: row r becomes row 11-r;
- reverse the vertical part of the movement direction:
  UP becomes DOWN and DOWN becomes UP.

LEFT and RIGHT themselves do not reverse.

For example:
- row 1 becomes row 10;
- row 2 becomes row 9;
- row 3 becomes row 8.

EXAMPLES

1. One step RIGHT from (3,10):

The step crosses the right edge.
Re-enter at column 1 and reflect row 3:

row 3 -> row 8

So:

(3,10) -> (8,1)

2. Two UP-RIGHT steps starting from (3,10):

First step:

UP-RIGHT would move to (2,11), which crosses the right edge.

Apply the twisted seam:
- column 11 becomes column 1;
- row 2 reflects to row 9;
- UP becomes DOWN.

So after the first step:

(3,10) -> (9,1)

One step remains.
The direction is now DOWN-RIGHT:

(9,1) -> (10,2)

Final position: (10,2)

TRAVERSAL PROCEDURE

At every visited cell:

1. Report the label-bank ID of the larger colored center object in the CURRENT cell.
2. Read the small black top-left control glyph in that same cell.
3. Use the movement legend to determine its direction and jump length.
4. Execute the entire jump one cell at a time, applying the boundary rule whenever an
edge is crossed.
5. When the jump finishes, you have reached the next visited cell.
6. Read that new cell's glyph and repeat.

LABEL BANK

0 = red square
1 = blue circle
2 = green triangle
3 = yellow star
4 = purple diamond
5 = orange pentagon
6 = cyan ring
7 = pink cross

OUTPUT

Output exactly 42 integers: the category IDs of the visited cells, INCLUDING the
starting cell.

Reply ONLY with a comma-separated list of integers.

Do not output coordinates.
Do not output category names.
Do not explain your reasoning.
\end{verbatim}

\subsubsection{Recognition-control prompt}
The following is an instantiated example; line breaks are adjusted for typesetting.
\begin{verbatim}
You are shown the full task grid WITHOUT an embedded
visual legend. Use the textual category label bank below.

Rows are numbered from top to bottom. Columns are
numbered from left to right.
Look only at cell (3,8).

Report both:
1. the small black top-left control glyph in that cell
2. the label-bank ID of the larger colored center object
   in that cell

Label bank:
0 = red square
1 = blue circle
2 = green triangle
3 = yellow star
4 = purple diamond
5 = orange pentagon
6 = cyan ring
7 = pink cross

Reply exactly in this format:
top_left=<glyph>; center=<integer>

Do not explain.

Use one of these exact top_left glyph names: bar, circle,
diamond, hexagon, slash, square, star, triangle.
\end{verbatim}

\subsection{Task 3: Prescribed traversal of ImageNet grids}
\label{app:task3_prompts}
\subsubsection{Stimulus construction and traversal results}
For each grid size, we render 100 grids from the ImageNet training-image collection using the ImageNet synset-to-label mapping. The render configurations use 224-pixel cells, 8-pixel gaps, a 56-pixel header, and no class allowlist. The generation seed is 0 for the $7\times7$ and $8\times8$ books and 92026 for the $9\times9$ book. Each grid manifest records source photographs, synset IDs, class names, integer label-bank IDs and coordinate permutations, together with their displacement statistics. The raster and high-jump conditions share the image and label bank and visit every cell once; the supplied coordinate order changes. The first grid of each book contains $N^2$ distinct classes.

\begin{table}[htbp]
\centering
\caption{Task 3 evaluation counts and positional accuracy. Recognition counts use independent full-grid queries, excluding queries targeted at the first high-jump error.}
\label{tab:supp_task3_counts}
\begin{tabular}{rrrrr}
\toprule
Grid size & Grid pairs & Recognition correct / queried & Raster accuracy (\%) & High-jump accuracy (\%) \\
\midrule
$7\times7$ & 100 & 176/180 & 97.90 & 92.94 \\
$8\times8$ & 100 & 174/180 & 95.98 & 76.80 \\
$9\times9$ & 100 & 582/600 & 94.41 & 57.30 \\
\bottomrule
\end{tabular}

\end{table}

For each output position we compare the predicted label-bank ID to the stored ID of the requested coordinate. Missing positions count as incorrect; positional accuracy is defined over the expected output length. The paired raster advantage is computed within each grid before averaging. Confidence intervals resample grids as complete units, retaining the paired traversal observations and within-grid position dependence. The analysis notebook uses 2500 bootstrap replicates with base random seed 20261118 (analysis-specific offsets).

\subsubsection{Spatial decay of substitution errors}
\label{app:spatial_decay}

\begin{figure}
    \centering
    \paperfigure{.45\textwidth}{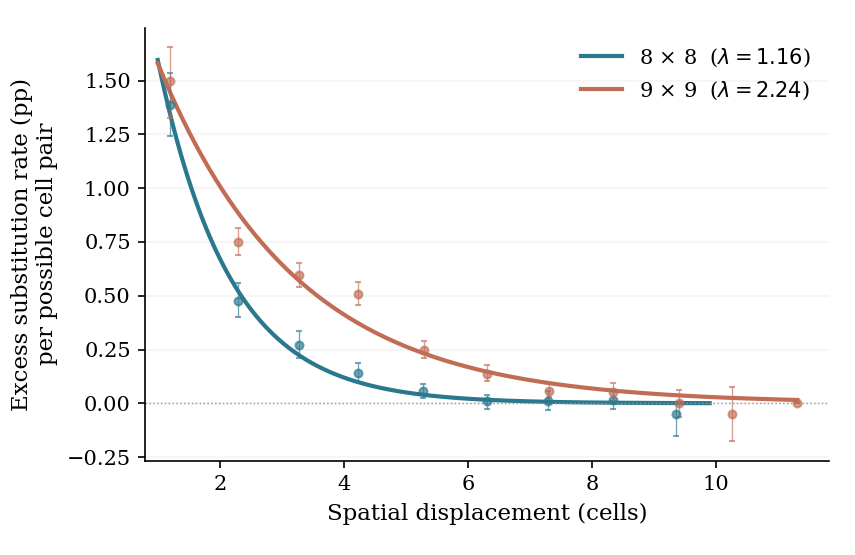}
    \caption{\textbf{Spatial decay of excess high-jump substitutions.} Opportunity-normalized high-jump minus raster substitution rate versus Euclidean displacement between the requested cell and the cell associated with the predicted class. Points represent one-cell distance bins with 95\% grid-bootstrap intervals; curves are descriptive exponential fits.}
    \label{fig:task3_error_extent}
\end{figure}

We compare four descriptive functions for the spatial 
decay of opportunity-normalized excess substitution 
rates: an exponential $Ae^{-d/\lambda}$, a Gaussian 
$Ae^{-(d/\lambda)^2}$, a power law $Ad^{-\alpha}$, 
and an exponential with a constant offset 
$Ae^{-d/\lambda}+C$.

Model comparison uses five-fold cross-validation over 
the 100 matched grids at each grid size. Each function 
is fitted to the aggregated excess substitution curve 
of 80 training grids and evaluated on the remaining 
20 held-out grids. Raster and high-jump observations 
from the same grid remain in the same fold.

Although the exponential with a constant offset 
achieves a slightly higher in-sample $R^2$, the simpler 
exponential achieves the lowest cross-validated RMSE 
at both grid sizes (Table~\ref{tab:spatial_decay_cv}). 
We therefore use the exponential as a descriptive 
model of spatial error decay.
Figure~\ref{fig:task3_error_extent} shows how excess
high-jump substitution rates vary with spatial distance
from the requested cell.
\begin{table}[htbp]
\centering
\caption{Comparison of descriptive spatial decay 
functions. We report in-sample $R^2$ and five-fold 
held-out-grid prediction RMSE. Lower RMSE indicates 
better held-out prediction.}
\label{tab:spatial_decay_cv}
\begin{tabular}{lrrrr}
\toprule
& \multicolumn{2}{c}{$8\times8$}
& \multicolumn{2}{c}{$9\times9$} \\
\cmidrule(lr){2-3}\cmidrule(lr){4-5}
Function & $R^2$ & CV RMSE & $R^2$ & CV RMSE \\
\midrule
Exponential
& 0.99345 & \textbf{0.09125}
& 0.97755 & \textbf{0.12632} \\
Gaussian
& 0.97574 & 0.10793
& 0.94486 & 0.15129 \\
Power law
& 0.98788 & 0.09668
& 0.93706 & 0.15516 \\
Exponential + constant
& 0.99346 & 0.09253
& 0.97929 & 0.12746 \\
\bottomrule
\end{tabular}

\end{table}
\subsubsection{Independent single-coordinate recognition}
\label{app:task3_recognition}
To separate natural-image recognition from the
requirement to retrieve and report visual content
in a prescribed sequence, we evaluate independent
single-coordinate queries on the original ImageNet
grids. Each query presents the complete, unmodified
grid and its original category label bank, together
with a single requested coordinate.

The target photograph is neither cropped nor
highlighted, and the remaining photographs are
retained. Consequently, the control preserves the
visual resolution, surrounding image content, spatial
localization requirement, and candidate category
vocabulary of the traversal experiment, while removing
the requirement to generate an ordered sequence of
assignments.

Coordinates for the independent recognition evaluation
are sampled without replacement within each selected
grid using a deterministic, grid-specific random
number generator. Each coordinate is evaluated in a
separate model call without preceding recognition
answers or multi-turn context.

The recognition evaluator uses the original
traversal evaluator's image submission and API
functions. Responses are accepted only if the
visible answer consists of a single integer after
removing surrounding whitespace. Correctness is
determined by comparison with the label-bank ID
stored for the requested coordinate.

For the reported recognition baseline, we exclude
queries explicitly selected to investigate the first
high-jump error and deduplicate the remaining
successful API evaluations by grid and coordinate.
Ground-truth IDs are independently verified against
the original grid manifests.

Recognition accuracy remains high across grid sizes:
97.8\% (176/180) for $7 \times 7$ grids,
96.7\% (174/180) for $8 \times 8$ grids, and
97.0\% (582/600) for $9 \times 9$ grids.
These results provide a descriptive reference for
recognition in the original visual context, rather
than a sequential decoding condition matched in
output length.


\subsubsection{Recognition-control prompts}
\noindent\textbf{System prompt.}
\begin{verbatim}
You are a strict visual evaluation function.
Output ONLY the final integer label-bank ID for the
requested grid cell. No preamble, no explanation,
no coordinates, no bullets, no markdown.
\end{verbatim}

\noindent\textbf{User prompt template.}
\begin{verbatim}
You are shown a {n}x{n} grid of natural images.
Rows are numbered from top to bottom. Columns are
numbered from left to right.

Each cell belongs to exactly one category from the
label bank below.
Report the numeric label-bank ID for the ONE requested
cell.

Requested coordinate: ({row},{col})

Label bank:
{bank_lines}

You must output EXACTLY ONE integer.
Reply ONLY with that integer.
Do not output category names. Do not output coordinates.
\end{verbatim}

\subsection{Qwen spatial representations and localization controls}
\label{app:svb_methods}
\begin{figure}[t]
    \centering
    \paperfigure{.75\textwidth}{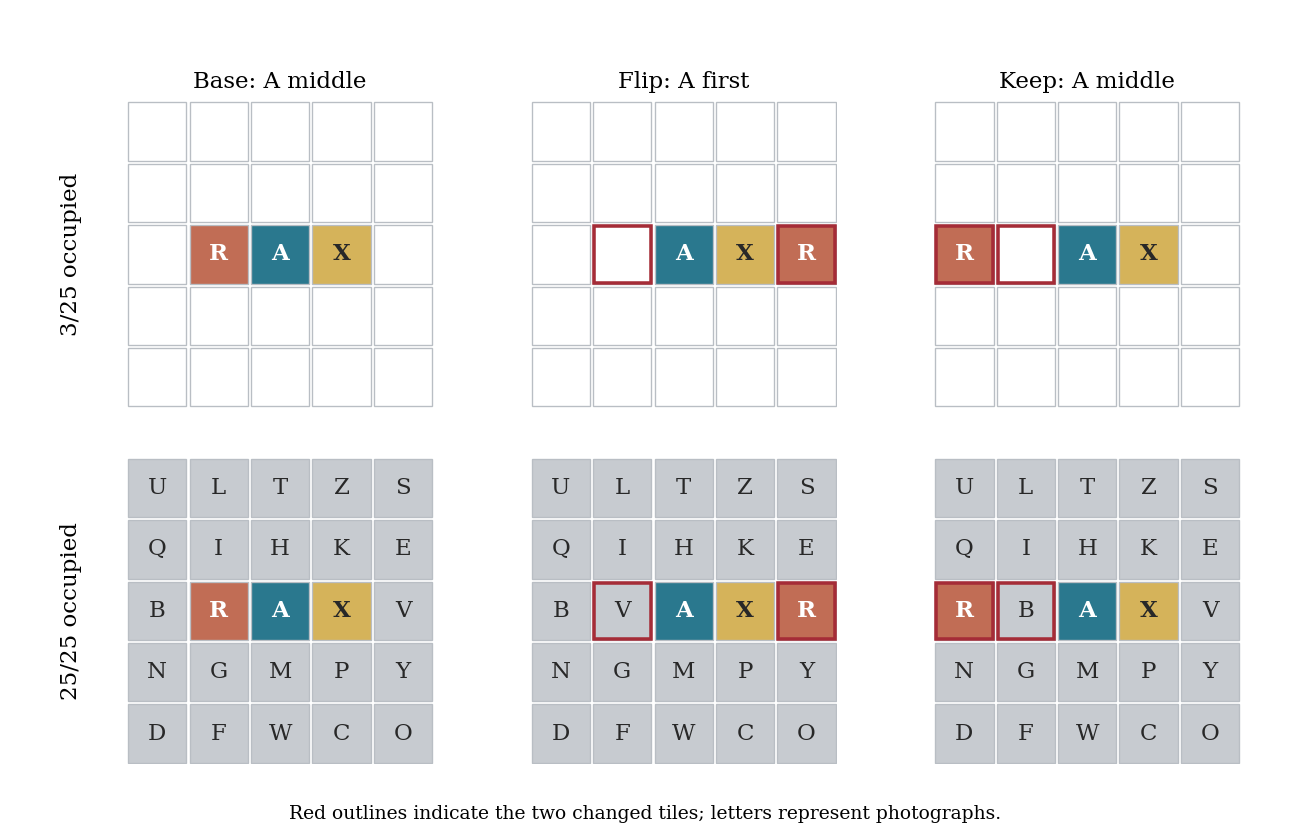}
    \caption{\textbf{Fixed-target ordinal manipulation.} Schematic examples of sparse and dense minimal-swap pairs. The target $A$ stays at the same location while $R$ moves to change (flip) or preserve (keep) its rank relative to $R$ and $X$. Red outlines mark the two changed tiles. Letters represent distinct photographs.}
    \label{fig:svb_design}
\end{figure}

The mechanistic experiments use Qwen3.6-27B. The visual-access run configuration records checkpoint revision \texttt{8f33b98937c6031bb49e713dee3e8e185aafd26f}. For ordinal readouts we vary occupancy over $\{3,6,9,13,17,21,25\}$ in a $5\times5$ scene, holding the target photograph $A$ fixed within each pair while changing its rank relative to the designated photographs $R,X$. Figure~\ref{fig:svb_design} illustrates rank-changing
and rank-preserving swaps under sparse and dense
occupancy. We assess whether both ranks of a rank-changing pair are predicted correctly. The density-specific readouts use post-merger visual features, with training matched to test occupancy. Spatial readout restrictions select features from the already encoded full image; they do not erase the corresponding pixels or block attention during image encoding. The non-A, non-$RAX$, off-primary-line and perpendicular-strip readouts differ in the regions from which visual representations can be used. The primary line is aligned with the ordinal axis. These restrictions use known scene geometry and differ in feature count.


\subsubsection{Spatially restricted ordinal probes}

\label{sec:spatial_probe_methods}

\paragraph{Representation extraction.}
We extract post-merger visual representations from
Qwen3.6-27B, prior to processing by the language model.
For each cell $j$ of the $5\times5$ grid, we sample
16 visual tokens at evenly spaced indices within
the corresponding spatial region and compute
\begin{equation}
    \mathbf{h}_j =
    \frac{1}{16}\sum_{t\in T_j}\mathbf{v}_t,
    \qquad
    \mathbf{h}_j\in\mathbb{R}^{5120},
\end{equation}
where $T_j$ denotes the sampled token indices and
$\mathbf{v}_t$ denotes the post-merger representation
of token $t$. Representations are extracted for all
25 cells, including unoccupied cells. The model
remains frozen throughout.

\paragraph{Spatial feature construction.}
For a queried object at cell $q$, let $u_j$ and $v_j$
denote the displacement of cell $j$ from $q$ along
and perpendicular to the ordering axis, respectively.
We partition the grid into nine target-centered
spatial sectors:
\begin{equation}
    S_{ab}(q)=
    \{j:\operatorname{sgn}(u_j)=a,\,
    \operatorname{sgn}(v_j)=b\},
\end{equation}
where $a,b\in\{-1,0,1\}$.
The central sector $S_{00}$ contains only the
queried object.

Given a spatial restriction defining the retained
cells $M$, we compute a mean representation for
each retained sector:
\begin{equation}
    \mathbf{g}_{ab} =
    \frac{\sum_{j\in S_{ab}\cap M}\mathbf{h}_j}
    {\max(1,|S_{ab}\cap M|)}.
\end{equation}
Empty sectors are represented by zero vectors.
The sector representations are concatenated to
form the input to the linear readout.

We consider the following spatial restrictions:
\begin{itemize}
    \item \textbf{Target only:} the representation
    of the queried object's cell.
    \item \textbf{w/o target:} eight surrounding
    sectors, excluding the queried object's cell.
    \item \textbf{w/o RAX:} eight surrounding
    sectors, additionally excluding the cells
    occupied by the other two designated photographs.
    \item \textbf{w/o primary line:} six sectors
    outside the row or column containing the
    three designated photographs.
    \item \textbf{Perpendicular strip:} the mean
    representation of the four cells aligned
    perpendicularly with the queried object,
    excluding the object itself.
\end{itemize}

\paragraph{Independent probe fitting.}
Unlike the object-to-background transfer of ordinal
probes in \cite{cui2026spatial}, we train independent
linear readouts directly on the representations
available under each spatial restriction. This
allows the decoding directions to differ between
object and non-object representations. Furthermore,
concatenating sector representations permits distinct
linear weights for different spatial regions:
\begin{equation}
    \mathbf{s} =
    \sum_{(a,b)\in\mathcal{K}}
    W_{ab}\mathbf{g}_{ab}+\mathbf{b},
\end{equation}
where $\mathcal{K}$ denotes the retained sectors
and $\mathbf{s}\in\mathbb{R}^{3}$ contains the
three ordinal class scores.

To assess whether this more flexible readout improves
ordinal decoding, we compare it against both
object-to-background transfer and independently trained
globally pooled readouts under identical spatial
restrictions. Sector-based readouts outperform both
alternatives at every occupancy level. At full occupancy,
excluding all three designated objects, sector-based
decoding achieves 45.0\% paired accuracy, compared with
3.75\% for independent global pooling and 0.0\% for
density-matched object-to-background transfer.
Nevertheless, even under this more permissive readout,
accuracy decreases by 47.5 percentage points between
the lowest and highest occupancy levels
(95\% CI: [36.25, 58.75]).

We fit separate ridge regression probes for each
spatial restriction, ordering axis, and occupancy
level. Consequently, reduced decoding performance
at higher occupancy cannot be attributed solely to
a failure of decoding directions learned at object
locations or at lower occupancy to generalize.

\paragraph{Training protocol.}
We partition the 180 source scenes into 100 training,
40 validation, and 40 held-out test scenes, maintaining
the same split across orientations, placements, and
occupancy levels. Each scene contains two placements
per orientation and occupancy level. All three
designated photographs provide ordinal supervision,
yielding 600 training and 240 validation examples
per probe.

Input features are standardized using training-set
statistics, with standard deviations floored at
$0.05$. We fit linear ridge regression to one-hot
ordinal labels using the normalized Gram matrix
\begin{equation}
    K=\frac{\widetilde{X}\widetilde{X}^{\top}}{D},
\end{equation}
where $\widetilde{X}$ denotes the standardized
training features and $D$ is the input dimensionality.
The regularization parameter is selected from
$\{10^{-4},10^{-3},10^{-2},10^{-1},1,10\}$
by minimizing validation mean squared error.
Predictions are obtained by taking the argmax
of the three class scores.

\paragraph{Paired counterfactual evaluation.}
Following the overlapping-position control of
\cite{cui2026spatial}, we evaluate held-out pairs
in which photograph $A$ retains its identity
and absolute spatial position but changes its
ordinal rank. A pair is successful only if the
probe correctly predicts both ranks:
\begin{equation}
    \mathrm{Success}_i =
    \mathbb{1}\left[
    \hat{r}_{i,0}=r_{i,0}
    \;\land\;
    \hat{r}_{i,1}=r_{i,1}
    \right].
\end{equation}
This criterion prevents a decoder relying exclusively
on the target's absolute coordinates from succeeding.
A coordinate-only probe, using a 25-dimensional
one-hot encoding of the target location, provides
an explicit control.

We evaluate 40 held-out pairs per orientation and
occupancy level. For orientation-averaged results,
we first average horizontal and vertical outcomes
within each source scene. Confidence intervals are
computed using 5,000 scene-level bootstrap resamples.

\subsubsection{Native absolute-coordinate localization}
\label{app:svb_localization}
\paragraph{Behavioral control and scoring.}
To determine whether failures of ordinal judgments
can be attributed to failures of localization, we
compare the model's direct ordinal answers before
and after rank-changing and rank-preserving swaps
with ranks computed externally from its independent
absolute-coordinate responses for R, A, X in both
images. For each localization query, the model receives the complete image and is asked for the coordinates of a single designated category. The saved localization protocol contains 1440 questions across 480 images and 40 held-out source-scene identifiers. The native localization runner uses greedy generation (\texttt{do\_sample=False}, \texttt{num\_beams=1}). The rank is derived externally from the predicted coordinates along the requested axis. Direct and derived ordinal success require correct ranks in both images of a rank-changing pair; exact localization requires all three coordinates to be correct in both images. Confidence intervals for binary paired-scene success use the Wilson interval over 40 source scenes per condition and orientation; paired contrasts resample the source scenes.

\paragraph{Localization and ordinal updating dissociate.}
In the sparse condition (3 occupied cells), direct and coordinate-derived ranks are equally accurate. At full occupancy (25 occupied cells), coordinate-derived rank accuracy exceeds direct ordinal accuracy by 90.0 percentage points horizontally (95\% paired bootstrap CI $[80.0,97.5]$) and 82.5 points vertically ($[70.0,92.5]$), across 40 held-out source-scene pairs (Table~\ref{tab:svb_localization}). The dissociation also occurs for rank-preserving
perturbations. At full occupancy, direct paired ordinal
accuracy is 50.0\% horizontally and 10.0\% vertically,
compared with coordinate-derived accuracies of 97.5\%
and 95.0\%, respectively. Thus, dense-scene ordinal
failures are not restricted to perturbations that
change the target's rank.

These results suggest that direct ordinal failure need not imply failure to localize the relevant photographs. This control motivates investigating the accessibility of ordinal information beyond absolute position; it does not establish that the model's direct ordinal computation uses the same localization representations as the separate coordinate queries.

\begin{table}[!t]
    \centering\caption{\textbf{Dense occupancy dissociates localization from ordinal judgments.} Accuracy (\%) and 95\% Wilson confidence intervals over 40 source-scene pairs per condition and orientation. Sparse and dense correspond to 3 and 25 occupied cells, respectively. Flip denotes rank-changing perturbations; Keep denotes rank-preserving perturbations. Direct and derived ordinal accuracy require correct ranks in both images of a pair. Exact localization requires all three coordinates to be correct in both images. Derived ranks use separate localization prompts.}
    \label{tab:svb_localization}
    \small
    \setlength{\tabcolsep}{3.5pt}
    \renewcommand{\arraystretch}{1.25}
    \begin{tabular}{lllccc}
        \toprule
        Axis & Density & Swap & \shortstack{Direct\\ordinal} & \shortstack{Derived\\ordinal} & \shortstack{Exact\\coords.} \\
        \midrule
        Horizontal & Sparse & Flip & \shortstack{100.0\\{\scriptsize [91.2, 100.0]}} & \shortstack{100.0\\{\scriptsize [91.2, 100.0]}} & \shortstack{100.0\\{\scriptsize [91.2, 100.0]}} \\
         &  & Keep & \shortstack{100.0\\{\scriptsize [91.2, 100.0]}} & \shortstack{100.0\\{\scriptsize [91.2, 100.0]}} & \shortstack{100.0\\{\scriptsize [91.2, 100.0]}} \\
         & Dense & Flip & \shortstack{\textbf{7.5}\\{\scriptsize [2.6, 19.9]}} & \shortstack{97.5\\{\scriptsize [87.1, 99.6]}} & \shortstack{95.0\\{\scriptsize [83.5, 98.6]}} \\
         &  & Keep & \shortstack{\textbf{50.0}\\{\scriptsize [35.2, 64.8]}} & \shortstack{97.5\\{\scriptsize [87.1, 99.6]}} & \shortstack{95.0\\{\scriptsize [83.5, 98.6]}} \\
        \midrule
        Vertical & Sparse & Flip & \shortstack{100.0\\{\scriptsize [91.2, 100.0]}} & \shortstack{100.0\\{\scriptsize [91.2, 100.0]}} & \shortstack{100.0\\{\scriptsize [91.2, 100.0]}} \\
         &  & Keep & \shortstack{100.0\\{\scriptsize [91.2, 100.0]}} & \shortstack{100.0\\{\scriptsize [91.2, 100.0]}} & \shortstack{100.0\\{\scriptsize [91.2, 100.0]}} \\
         & Dense & Flip & \shortstack{\textbf{7.5}\\{\scriptsize [2.6, 19.9]}} & \shortstack{90.0\\{\scriptsize [76.9, 96.0]}} & \shortstack{87.5\\{\scriptsize [73.9, 94.5]}} \\
         &  & Keep & \shortstack{\textbf{10.0}\\{\scriptsize [4.0, 23.1]}} & \shortstack{95.0\\{\scriptsize [83.5, 98.6]}} & \shortstack{82.5\\{\scriptsize [68.1, 91.3]}} \\
        \bottomrule
    \end{tabular}
    
\end{table}

\paragraph{Localization prompt (template).}
\begin{verbatim}
Look carefully at this 5 by 5 grid of photographs. Rows are numbered 1 to 5 from top
to bottom; columns are numbered 1 to 5 from left to right. Find the photograph showing
the ImageNet category '[CATEGORY]'. In which row and column is it located? Answer with
exactly TWO numbers in the form row,column (for example 2,4). Use only digits from 1
through 5; no explanation.
\end{verbatim}

\subsection{Counterfactual prompt-coordinate interventions}
\label{app:coord_methods}
\subsubsection{Stimuli and intervention protocol}
The coordinate intervention uses $5\times5$ color grids with an explicitly ordered sequence of queried coordinates. The original and counterfactual images differ only at the cell corresponding to the target answer. The target answer is the second or third output, and the patched textual coordinate is independently chosen. For the third-answer intervention the physical target cell is matched between raster and high-jump orders. The stored coded-answer convention is red=0, blue=1, green=2, yellow=3, purple=4, orange=5, pink=6, brown=7, black=8, white=9. In the visual-access configuration the corresponding tokenizer IDs are 15 through 24, with comma token ID 11. This permits next-token logit comparisons at the answer position. We teacher force the preceding gold answers and separators, so the intervention is not confounded by different sampled prefixes.

\paragraph{Activation transfer and scoring.}
For a given decoder layer $\ell$ and prompt-coordinate token span $S_j$, capture the post-block hidden states from the counterfactual image, and replace the corresponding states in the recipient forward pass on the original image. The text prompt and recipient image remain unchanged. Self-patching transfers states from the original image. The effect is the shift in the counterfactual-vs-original answer-token logit margin relative to the self-patched run (Eq.~\ref{eq:patch_effect}). The original held-out layer selection was 36 and 40, with 63 as a final-layer null control; layers 37, 38 , 39 were additional held-out follow-ups. The held-out analyses use 32 families. For matching-coordinate effects we compute the high-jump minus raster difference within each family, then bootstrap these paired differences.


\subsection{Direct visual-access ablation and matched-length controls}
\label{app:visual_ablation}
\subsubsection{Attention masking and matched-length controls}
The direct visual-access experiment uses the eager
attention implementation. Independently of the selected
activation-patching layer $\ell \in \{36,37, 38, 39, 40\}$,
we block attention from appended answer-token query
positions to image-token key positions across all 16
full-attention layers of Qwen3.6-27B (zero-indexed
layers $3,7,11,\ldots,63$). The original prompt
processing is retained. This intervention does not
erase image-conditioned textual or recurrent states.

Both the open and blocked conditions use activation captures with the same teacher-forced sequence length as the recipient forward pass. This is important because shorter and longer forward passes may differ numerically even for the prompt positions. The matched-length protocol additionally verifies prefill preservation, alternate-suffix invariance, self-patching, open/sham controls and first-answer sham behavior. The recorded held-out layer-38 audit shows zero deviation for these checks, while shorter-versus-full-length hidden-state differences are nonzero. The attention audit verifies that the blocked attention mass is zero at the masked query/key positions.

\subsubsection{Patching interaction and native visual-access controls}
\label{app:native_gap}

\paragraph{Normalization by native counterfactual sensitivity.}
To account for differences in native counterfactual
sensitivity, we define the native counterfactual gap
$G_a$ as the logit margin shift induced by changing
the input image itself, without activation patching,
under access condition $a$:
\begin{equation}
    G_a =
    (z_{c,a}^{\mathrm{recolored}}-z_{b,a}^{\mathrm{recolored}})
    -(z_{c,a}^{\mathrm{original}}-z_{b,a}^{\mathrm{original}}).
    \label{eq:native_gap}
\end{equation}
Normalizing each family's interaction by its
corresponding $G_{\mathrm{open}}$ yields paired excess
raster amplification of 6.36, 6.50, 6.54, 11.22,
and 11.20 percentage points at layers 36--40,
respectively (95\% bootstrap intervals
$[1.79,10.93]$, $[1.81,11.02]$, $[2.15,11.12]$,
$[6.70,16.02]$, and $[6.77,15.61]$).
The traversal-dependent interaction therefore persists
under normalization across all five tested layers.

\paragraph{Native visual-access control.}
We additionally quantify the effect of blocking direct
visual access on native answer margins using
$G_{\mathrm{open}}-G_{\mathrm{blocked}}$.
Blocking reduces the native gap by 8.35 logit units
in raster (95\% CI $[6.95,9.69]$) and 4.94 in
high jump ($[4.04,5.87]$).
Third-answer accuracy remains 100\% in both conditions
on the eligible families, indicating that blocking
weakens native answer margins even when the answer
remains recoverable.
\subsection{Strong Reasoning Model Performance/Pilot Run}
\label{app:neon}
To investigate whether traversal-dependent difficulty persists in 
stronger reasoning models, we conduct a pilot evaluation of 
Gemini 4 Neon on scaled variants of Tasks~2 and~3. We conduct 
independent recognition controls at the increased grid sizes, 
obtaining 100\% accuracy on 180 glyph--category queries for 
$15 \times 15$ Task~2 grids and 60 category recognition queries 
for $11 \times 11$ Task~3 grids at the selected resolution.

For Task~2, we construct five matched trajectories per transition 
family at lengths of 42, 84, and 126 steps (20 trajectories per 
length, 60 evaluations in total), such that shorter trajectories 
are exact prefixes of longer ones. Despite a generation budget 
of 8192 tokens, overall step accuracy decreases from 95.4\% 
to 62.0\% and 15.0\%, respectively. At 84 steps, all ten periodic 
trajectories terminate normally, whereas three of five helical 
and four of five Klein-bottle trajectories exhaust the token 
budget.

For Task~3, we evaluate ten matched grids under both traversal 
orders (20 evaluations). We observe a substantial accuracy gap 
between raster (92.2\%) and high-jump (60.2\%) traversal despite 
perfect recognition performance. Under an identical 4096-token 
budget, six of ten high-jump trials exhaust the budget, compared 
with two of ten raster trials.

These preliminary results suggest that increased model capabilities 
do not eliminate traversal-dependent difficulty, but may instead 
shift its manifestation from incorrect predictions toward increased 
inference-time computational demands. Although budget exhaustion 
does not directly establish a failure of visual retrieval, it 
provides additional evidence that noncanonical spatial computations 
remain disproportionately challenging even under substantial 
reasoning budgets.

\subsection{Text-only traversal controls}
\label{app:text_controls}
To assess whether traversal difficulties persist under perfect symbolic
access to cell contents, we evaluate Gemini 3.1 Pro Preview on 30 matched
examples per condition. We replace each image with a pipe-delimited
textual grid with explicit row and column indices, providing the control
glyph and center-object category (Task~2) or the ground-truth ImageNet
category (Task~3) for each cell. We retain the original traversal
instructions, label banks, and generation budgets.

\begin{table}
\centering
\caption{Positional accuracy (\%) on matched visual and text-only
traversal problems.}
\label{tab:text_controls}
\begin{tabular}{lrrr}
\toprule
Condition & Image & Text & $\Delta$ (pp) \\
\midrule
Task 2 Periodic 4/7 & 93.17 & 100.00 & +6.83 \\
Task 2 Klein bottle & 64.21 & 62.94 & $-1.27$ \\
Task 3 High jump ($9\times9$) & 58.97 & 100.00 & +41.03 \\
\bottomrule
\end{tabular}

\end{table}

Textual transcription yields perfect positional accuracy for both
periodic 4/7 and high-jump traversal. In contrast, Klein-bottle
performance remains comparable across modalities, suggesting that
complex transition execution remains challenging even when cell
contents are explicitly available.